\documentclass{article} 
\usepackage{iclr2027_conference,times}
\usepackage[T1]{fontenc}
\usepackage{amsmath,amssymb,amsthm,mathtools,bm}
\usepackage{booktabs,tabularx,array,enumitem}
\usepackage{xcolor}
\newtheorem{theorem}{Theorem}[section]
\newtheorem{proposition}[theorem]{Proposition}
\newtheorem{lemma}[theorem]{Lemma}
\newtheorem{corollary}[theorem]{Corollary}
\theoremstyle{definition}

\newtheorem{assumption}[theorem]{Assumption}
\newtheorem{condition}[theorem]{Condition}
\theoremstyle{remark}
\newtheorem{remark}[theorem]{Remark}

\newcommand{\diag}{\operatorname{diag}}
\newcommand{\Normal}{\mathcal N}

\newcommand{\risk}{\mathcal R}
\newcommand{\cost}{\mathcal C}
\newcommand{\SA}{\Sigma_A}

\newcommand{\reviewcell}[3]{\shortstack[c]{$#1$\\[1pt]$[#2,#3]$}}
\newcommand{\reviewpair}[2]{\shortstack[c]{$#1$\\[1pt]$#2$}}

\usepackage{amsmath,amsfonts,bm}

\def\eqref#1{equation~\ref{#1}}

\def\1{\bm{1}}

\DeclareMathAlphabet{\mathsfit}{\encodingdefault}{\sfdefault}{m}{sl}
\SetMathAlphabet{\mathsfit}{bold}{\encodingdefault}{\sfdefault}{bx}{n}

\usepackage{xurl}

\usepackage{hyperref}

\title{Better Reviews, Busier Area Chairs: Why a Little Human Judgment Matters in AI-Assisted Review}

\author{Qichuan Yin \\
University of Chicago \\
\texttt{qichuan@uchicago.edu}
\And
Linwei Xin \\
Cornell University \\
\texttt{lx267@cornell.edu}
}

\iclrfinalcopy 
\begin{document}

\maketitle
\lhead{Preprint}
\begin{abstract}
Growing submission volumes have intensified interest in AI-assisted peer review, but its benefits depend on the expert effort required to turn reviews into reliable decisions. We study the downstream workload of Area Chairs (ACs), whose capacity to integrate reports and determine what requires further assessment can become a bottleneck. 
We develop a Bayesian framework linking AI-assisted reports to the AC's downstream workload, defined as the minimum additional assessment cost required to estimate paper quality at a fixed reliability target.
We establish a paradox: AI assistance can improve both individual report accuracy and the panel's aggregate assessment while increasing AC workload, even when the AC chooses assessments adaptively and optimally.
We further show that a small amount of independent reviewer judgment may be sufficient to eliminate this increase and substantially reduce AC workload.
Experiments using expert-annotated real reviews from
\textsc{PeerReview Bench} are consistent with these theoretical findings.
Our results highlight the value of preserving independent human judgment when designing AI-assisted review processes.
\end{abstract}

\section{Introduction}
AI assistance has the potential to ease the burden of peer review by helping reviewers understand papers and prepare their reports. Whether it also reduces the human effort required to reach a reliable publication decision remains less clear. 
An Area Chair (AC) must combine several reports and determine what issues still require independent investigation before making a recommendation. 
More accurate reports would naturally be expected to reduce this downstream burden. 
Contrary to this intuition, we show that AI assistance can instead increase the verification needed to reach the same level of reliability, and characterize when retaining a small amount of reviewers' independent judgment within AI-assisted reports is sufficient to avoid this increase.

The practical stakes lie in the limited capacity to turn reviews into reliable decisions as submission volumes continue to grow. While initial assessments are distributed across multiple reviewers, each paper’s reports must ultimately be reconciled by an AC exercising expert judgment.
NeurIPS 2025, for example, handled 21,575 submissions with 1,663 ACs and 199 SACs, and its organizers identified recruiting experienced committee members at scale as a challenge \citep{neurips2025reviewprocess}. Journals face the same constraint: \emph{Operations Research}, a premier journal in the fields of operations research and management/decision sciences, permits Associate Editors, the journal counterparts of conference ACs, to recommend desk rejection with brief justifications in order to conserve limited editorial capacity \citep{ward2026llm}.
If AI assistance saves reviewer time while increasing downstream verification, it shifts work from the many to the few. When AC capacity becomes the bottleneck, time saved in preparing reviewer reports may not increase the number of reliable decisions the process can support.
We therefore analyze AC verification as a distinct constraint on the benefits of AI-assisted reviewing.

The mechanism begins with correlation among LLM responses. AI-generated reviews often raise overlapping concerns, even when produced by different AI models \citep{kim2026limits}. 
When reviewers rely heavily on such drafts, their reports can become more homogeneous, emphasizing the same aspects of a paper while leaving similar questions insufficiently examined.  
These shared limitations reduce the complementary information available across reports, so agreement need not reflect independent confirmation. 
The verification burden therefore depends on both overall accuracy and where uncertainty remains.
Assistance can improve the panel’s aggregate assessment while leaving uncertainty concentrated in aspects that are costly for the AC to investigate. 
The effort required to resolve this remaining uncertainty can outweigh the gains from improved overall accuracy, thereby increasing the total verification required to reach the same reliability target.
In this sense the risk is systemic \citep{miao2026ai}. It can arise even when every individual report is more accurate and thus may not be apparent from the quality of any single review.

To the best of our knowledge, we are the first to identify and formally characterize this AC workload paradox in AI-assisted peer review. 
We develop a Bayesian framework that connects the information in assisted reports to the minimum additional verification an AC must perform to meet a fixed reliability target. 
We show that assistance can improve both individual report accuracy and the panel’s aggregate assessment while increasing this downstream burden, even when the AC accounts for dependence among reports and chooses verification optimally. 
This identifies a distinct limitation of AI-assisted reviewing: improvements in report accuracy need not translate into less expert effort at the decision stage.
This raises a practical question:
\begin{center}
How can AI assistance ease reviewers’ workload without increasing the AC’s verification burden?
\end{center}

\begin{figure}[t]
\centering
\includegraphics[width=\linewidth]{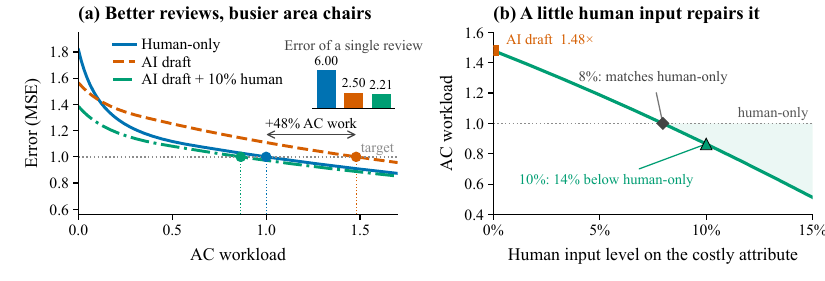}
\caption{\textbf{Better reviews, busier area chairs; a little independent human judgment repairs it.}
(a) Error of the AC's quality estimate against AC workload;
(b) AC workload as independent human judgment is added on the costly attribute.
See Section \ref{sec:verification-paradox} for setting details and Section~\ref{sec:effort-repair} for the repair.}
\label{fig:one}
\end{figure}

Our theoretical framework points to a possible remedy: retaining a small amount of each reviewer’s independent judgment within the AI-assisted report. When reports rely heavily on AI drafts, even limited human input can supply valuable complementary information and substantially reduce downstream verification. 
We characterize conditions under which this input is sufficient to recover the human-only AC workload benchmark while preserving the benefits of AI assistance.
Figure~\ref{fig:one} illustrates both results in a two-attribute instance. AI drafts make every report more accurate yet require $48\%$ more AC work to reach the same reliability target, and independent judgment on a single attribute, at a weight of only $10\%$, brings the workload $14\%$ below the human-only benchmark. 

We examine both the paradox and the proposed remedy through semi-synthetic experiments using expert-annotated human and AI reviews from \textsc{PeerReview Bench} \citep{kim2026limits}. The results show a pattern consistent with the paradox: AI reports exhibit higher individual quality but greater AC inspection burden, accompanied by significantly more repetition across reports. Incorporating limited human input into AI drafts significantly improves coverage of distinct, expert-validated concerns and reduces inspection burden.
Using only a quarter of the items from the paired human review brings the workload point estimate close to the human-only baseline.

\subsection{Related Work}
\label{sec:related-work}

\paragraph{AI-assisted peer review.}
Growing submission volumes have motivated increasing interest in AI-assisted peer review.
Prior work highlights the potential of LLMs to improve review quality and efficiency, including providing useful scientific feedback and helping reviewers refine their reports \citep{liang2024can,chen2025envisioning,bhargava2026fighting,thakkar2026large}.
Recent studies examine the quality of AI-generated reviews \citep{kim2026limits} and how LLM-use policies affect the review process \citep{kim2026use}.
Closest to ours is the concurrent and independent work of \citet{gans2026designing}, which studies how providing reviewers with a common AI-generated report changes what they investigate.
All of this concerns how reviews are produced. Downstream, reviews become decisions at the AC stage, where one experienced person reconciles several reports and decides what still needs checking.
Experienced people are the slowest-growing resource in an expanding field. Submissions grow with newcomers, experienced chairs only with years spent in the field, so this stage becomes a bottleneck as the field grows \citep{neurips2025reviewprocess}.
 
We complement these studies by examining how reviewer assistance changes the minimum additional assessment cost an AC must incur to estimate paper quality at a fixed reliability target.

\paragraph{Correlated errors and collective outcomes.}
Research on algorithmic monoculture shows that adopting a more accurate common algorithm can reduce collective welfare
\citep{kleinberg2021algorithmic}.
Similar findings arise in other domains, including content creation \citep{doshi2024generative}.
More recently, \citet{kim2025correlated} document substantial correlated errors among LLMs, even across distinct architectures and providers. 
We connect these error correlations to the AC's downstream
assessment workload and characterize conditions under which
limited independent human input suffices to eliminate the
resulting workload increase.

\paragraph{Systemic risks, accountability and governance of AI review.}
Beyond the quality of individual reviews, a growing body of work treats AI review as a systemic risk to the review process and asks how it should be governed. 
One line of work detects and monitors LLM-written reviews \citep{liang2024monitoring,rao2025detecting}; another evaluates LLM-use policies experimentally \citep{kim2026use} or designs review mechanisms \citep{gans2026designing}.
On accountability, \citet{miao2026ai} view AI review as a systemic risk and propose ledgers that record each review claim so that authors can dispute it and ACs can rule on it. 
Venues have begun adopting detection and disclosure requirements \citep{iclr2026response,icml2026violations,iclr2027}.
Our results identify a systemic risk of this kind that is invisible at the level of individual reviews. Assistance can make every report more accurate while leaving the panel less informative and placing more burden on the AC. It could also guide the design of mechanisms.

\paragraph{Human--AI collaboration.}
More broadly, our work relates to the growing literature on human--AI collaboration, which investigates how human and machine capabilities complement one another and how their interaction shapes joint performance \citep{bansal2021does,vaccaro2024combinations,yin2026synthetic}.
We study this question in a setting where several assisted reviewers provide information to an AC, focusing on how independent reviewer judgment affects the AC's subsequent assessment burden.

\section{Model Formulation}
\label{sec:model}
Typically, authors submit papers to journals or conferences under a self-selected contribution category (e.g., theoretical contribution, methodological innovation, or empirical study). Under each category, the venue evaluates the paper's quality against a rubric. We model the quality of a paper by
\begin{equation*}
q=\theta^\top x,\qquad
x\sim\Normal(m_0,\Lambda),\qquad
\Lambda\succ0,
\label{eq:quality}
\end{equation*}
where $x\in\mathbb{R}^d$ is a latent feature vector of the submitted paper, representing, for instance, the correctness of the main technical claim, the validity of the experiments, and novelty relative
to prior work. The public rubric $\theta\in\mathbb{R}^d$ specifies how the venue weighs these
attributes in its assessment of the paper's overall quality. The AC estimates
quality by assessing these attributes and combining them according to the rubric.  

\paragraph{Human-only reports and AI-assisted reports.} The AC decides on the paper's acceptance, helped by $K$ reviewers who estimate latent feature $x$. Traditionally, reviewers review the paper without a generative model drafting the report or summarizing the paper. We call these \emph{human-only} reports. The reviewer may use an AI model for polishing, but the assessment itself is first drafted by the reviewer. We model a human-only report by
\begin{equation}
Y_j^H=x+\epsilon_j,\qquad
\epsilon_j\overset{\mathrm{iid}}{\sim}\Normal(0,\Sigma),
\qquad \Sigma\succ0.
\label{eq:human}
\end{equation}

As LLM use spreads, reviewers increasingly use AI models to help
understand a paper, examine its technical claims, identify strengths and
weaknesses, and even draft their reviews. Reviewers may then verify,
revise, or supplement the AI-generated assessment with their own
understanding and judgment. We call the resulting reports \emph{assisted}
reports. To model them, we let the AI model first provide an initial estimate
\begin{equation*}
D_j=x+b+\zeta_j,\qquad
b\sim\Normal(0,T_D),\qquad
\zeta_j\overset{\mathrm{iid}}{\sim}\Normal(0,\Sigma_D), \qquad \Sigma_D \succ 0,
\label{eq:ai-draft}
\end{equation*}
where $T_D\succeq0$ and $\Sigma_D\succ0$.
Here, $b$ captures a paper-specific error shared across AI-generated assessments. This shared component is motivated by documented preferences for linguistic presentation in LLM evaluation \citep{wu2025style} and substantial error correlations across models, including those with different
LLMs \citep{kim2025correlated}.
The term $\zeta_j$ captures reviewer-specific variation associated with model choice, prompting strategy, and
review workflow.
We assume that $x$, $b$, $(\epsilon_j)_{j=1}^K$, and
$(\zeta_j)_{j=1}^K$ are mutually independent.

We model an assisted report as a weighted combination of the
AI-generated assessment $D_j$ and the assessment $Y_j^H$ that the reviewer would produce under independent human-only reviewing:
\begin{equation*}
Y_j^A=(I-E)D_j+EY_j^H,\qquad
E=\operatorname{diag}(e_1,\ldots,e_d),\qquad 0\le e_i\le1.
\label{eq:mixing}
\end{equation*}
The coefficient $e_i$ represents reviewer input on attribute $i$, measured by the contribution of human judgment to the final assessment. The remaining weight $1-e_i$ represents reliance on AI.
These weights may differ across attributes but, for simplicity, we assume they are fixed and common across reviewers. The endpoints $E=0$ and $E=I$ recover the AI-generated assessment and the human-only report, respectively.

Writing $\beta=(I-E)b$ and
$\widetilde\epsilon_j=(I-E)\zeta_j+E\epsilon_j$, we obtain
\begin{equation*}
\begin{aligned}
Y_j^A=x+\beta+\widetilde\epsilon_j,\quad \beta\sim\Normal(0,T), \quad \widetilde\epsilon_j\overset{\mathrm{iid}}{\sim}\Normal(0,\SA)
\end{aligned}
\label{eq:assisted}
\end{equation*}
Here, $T=(I-E)T_D(I-E)^\top, \SA=(I-E)\Sigma_D(I-E)^\top+E\Sigma E^\top$ and $\beta$ is independent of
$\widetilde\epsilon_j$.
Compared to Equation~(\ref{eq:human}), assisted reports contain
a shared error component inherited from AI, with covariance $T$, and change the reviewer-specific error covariance from $\Sigma$ to $\SA$.
Reviewer input level $E$ determines both components and therefore
the accuracy of the resulting report.
An individual assisted report has error covariance $T+\SA$.
To examine whether better individual reports also reduce the
AC's workload, we make the following assumption.

\begin{assumption}[Individual improvement]
\label{ass:individual}
An individual assisted report has a strictly smaller error
covariance than a human-only report: $T+\SA\prec\Sigma$.
\end{assumption}

Under Assumption~\ref{ass:individual}, $u^\top Y_j^A$ has
lower mean-squared error than $u^\top Y_j^H$ as an estimate
of $u^\top x$, for every $u\ne0$.
This includes the paper's quality $q=\theta^\top x$.

\subsection{Information available to the AC}
\label{sec:report-information}

We first consider the information the AC can obtain from the
$K$ reviews without independently checking the paper.
For $g\in\{H,A\}$, let $\bar Y^g=K^{-1}\sum_{j=1}^K Y_j^g$.
The panel means have error covariances
\begin{equation}
\Omega_H=\frac{\Sigma}{K},\qquad
\Omega_A=T+\frac{\SA}{K}.
\label{eq:omega}
\end{equation}
Reviewer-specific errors average out across reviewers, whereas the shared error remains. Further, since
$Y_j^A-\bar Y^A$ is independent of $\beta$,
the sample covariance or disagreement level across reports estimates does not capture information about the shared error.

To characterize the best estimate available from the reports only, we consider an AC who knows $E$ and all model parameters but observes only the submitted reports. 
This benchmark allows the
AC to account correctly for their dependence.
The panel mean $\bar Y^g$ is a sufficient statistic for $x$:
it carries the same information about $x$ as
$Y_1^g,\ldots,Y_K^g$.
Applying Bayes' rule, we know 
\begin{equation}
\begin{aligned}
x\mid Y_1^g,\ldots,Y_K^g&\sim\Normal(m_g,V_g), \quad V_g=(\Lambda^{-1}+\Omega_g^{-1})^{-1}, \quad m_g=V_g\bigl(\Lambda^{-1}m_0+\Omega_g^{-1}\bar Y^g\bigr).
\end{aligned}
\label{eq:initial-v}
\end{equation}
See Appendix~\ref{app:posterior-updates} for details. Under squared-error loss, the Bayes estimator of $q$ is
$\theta^\top m_g$, with minimum posterior mean-squared error
$\theta^\top V_g\theta$.
This is the uncertainty that remains after optimally combining
the submitted reports.

\subsection{AC workload and reliability}
\label{sec:workload}
In practice, the AC may devote additional effort to examining
the paper, checking reviewers' assessments, and identifying
strengths or weaknesses that the reports have overlooked. 
We model this additional work through $L$ assessment tasks,
with directions $a_\ell\in\mathbb{R}^d$, $\ell=1,\ldots,L$.
Allocating effort level $t_\ell>0$ to task $\ell$ produces a measurement
\begin{equation*}
Z_\ell=a_\ell^\top x+\eta_\ell,\qquad
\eta_\ell\sim\Normal(0,1/t_\ell),
\label{eq:verification}
\end{equation*}
at cost $c_\ell t_\ell$, where $c_\ell>0$.
A zero allocation omits the task.
For a fixed allocation, the measurement errors are mutually
independent and independent of $x$ and the original report errors.
The task-specific costs $c_\ell$ capture differences in the work required to obtain the same measurement precision.

The AC combines the submitted reports with these independent
measurements. For a fixed allocation $t$, the posterior
covariance and minimum posterior mean-squared error are
\begin{equation}
V_g(t)=
\left(
V_g^{-1}+\sum_{\ell=1}^L t_\ell a_\ell a_\ell^\top
\right)^{-1},
\qquad
\risk_g(t)=\theta^\top V_g(t)\theta.
\label{eq:posterior-update}
\end{equation}
See Appendix~\ref{app:posterior-updates} for details.
The minimum risk is attained by the posterior mean of $q$.
For a target mean-squared error $\varepsilon>0$, define the
minimum additional AC workload by
\begin{equation*}
W_g(\varepsilon)=
\min_{t\in\mathbb{R}_+^L}
\left\{
\sum_{\ell=1}^L c_\ell t_\ell:
\risk_g(t)\le\varepsilon
\right\}.
\label{eq:workload}
\end{equation*}
The quantity $W_g(\varepsilon)$ measures the minimum cost required for the AC to reach the target accuracy. We set $W_g(\varepsilon)=+\infty$ if the constraint is infeasible.
If $\theta^\top V_g\theta\le\varepsilon$, the reports alone
already meet the target, and no additional assessment is needed. We next show $W_g(\varepsilon)$ is
the minimum cost for all possible policies.

\begin{proposition}
\label{prop:operational}
Allow the AC to choose each assessment task, its effort,
and when to stop based on the reports and previous measurements.
Among policies that stop almost surely, the minimum expected
assessment cost of producing a final estimate $\widehat q$
with $\mathbb E[(\widehat q-q)^2]\le\varepsilon$
is $W_g(\varepsilon)$.
\end{proposition}

Thus, $W_g(\varepsilon)$ characterizes the minimum expected
workload required to meet the reliability target, even when
the AC chooses assessments adaptively.

\section{Better Reviews Can Increase AC Workload}
\label{sec:verification-paradox}
Assumption~\ref{ass:individual} concerns individual reports, whereas
the AC's information is governed by the panel covariances in
Equation~(\ref{eq:omega}). Individual improvement, $T+\SA\prec\Sigma$,
does not imply panel information dominance,
$\Omega_A\preceq\Omega_H$. 
\begin{condition}[Dominance]
\label{cond:dominance}
$\Omega_A\preceq\Omega_H$.
\end{condition}

Averaging removes reviewer-specific error but
not the shared error, so more accurate reports can leave the panel less informative in some directions. Whether such a loss costs the AC work depends on which directions the AC can verify and at what price.

\begin{proposition}
\label{prop:dominance}
For fixed $\theta \ne 0$, Condition \ref{cond:dominance} holds if and only if $W_A(\varepsilon)\le W_H(\varepsilon)$
for every assessment menu, positive cost vector, and target
$\varepsilon>0$. 
\end{proposition}

Read in the contrapositive, Proposition~\ref{prop:dominance} says that whenever Condition \ref{cond:dominance} fails, for every rubric, there are an assessment menu, positive costs, and a target for which assisted reviewing requires strictly more AC workload; the proof in Appendix \ref{app:dominance} exhibits one with finite workloads, i.e.,
$W_H(\varepsilon)<W_A(\varepsilon)<\infty$. 
Since dominance can fail under Assumption~\ref{ass:individual}, i.e., the individual improvement assumption, this is
already the paradox in qualitative form. 
In the following, Theorem~\ref{thm:verification-paradox} quantifies the loss for a given AC.
 
\paragraph{The AC's work strategy design.}
Consider first an AC who sets the reports aside. Write
$J(t):=\sum_{\ell=1}^L t_\ell a_\ell a_\ell^\top$ for the information
generated by an effort allocation $t$. The minimum cost of learning $q$ to unit precision from assessments alone is
\begin{equation}
W_0:=\inf\Big\{\sum_{\ell=1}^L c_\ell t_\ell:\
t\in\mathbb{R}^L_+,\ J(t)\succ0,\ \theta^\top J(t)^{-1}\theta\le1\Big\}.
\label{eq:design-problem}
\end{equation}
We assume the infimum is attained at some $\tilde t$ with $J(\tilde t)\succ0$. Let $w^*:=J(\tilde t)^{-1}\theta$.
 
\begin{theorem}
\label{thm:verification-paradox}
Fix a menu, positive costs, and a rubric $\theta\ne0$ as above. There
is $\varepsilon_*\in(0,\infty)$, given in
Appendix~\ref{app:verification-paradox}, such that for every
$0<\varepsilon<\varepsilon_*$,
\begin{equation}
W_g(\varepsilon)=\frac{W_0}{\varepsilon}
-W_0\,w^{*\top}\big(\Lambda^{-1}+\Omega_g^{-1}\big)w^*,
\qquad g\in\{H,A\},
\label{eq:exact-workload}
\end{equation}
and therefore
\begin{equation}
W_A(\varepsilon)-W_H(\varepsilon)=W_0\,w^{*\top}(\Omega_H^{-1}-\Omega_A^{-1})\,w^*. 
\label{eq:exact-gap}
\end{equation}
\end{theorem}
 
Only $\Omega_H^{-1}-\Omega_A^{-1}$ on the right of Equation~(\ref{eq:exact-gap}) depends on the reports. $W_0$ and $w^*$ are fixed by the menu, costs and rubric. Assistance therefore increases the AC's work exactly when the assisted panel is less precise along $w^*$, $w^{*\top}\Omega_A^{-1}w^*<w^{*\top}\Omega_H^{-1}w^*$, 
however much more precise it is elsewhere; the direction $w^*$ determines which differences in
initial precision affect the workload gap.
Below $\varepsilon_*$, under both human-only and assisted setting, the AC ends at the same posterior covariance $\varepsilon w^*$ between $x$ and $q$, so the gap is the cost of reaching this common endpoint from different starting precisions.

For attribute-specific assessments ($L=d$ and task $i$ measures attribute $i$) with diagonal $\Lambda$, $\Sigma$,
$T$, and $\SA$ and $\theta_i\ne0$, the design problem separates across
attributes, $w^*_i\propto\operatorname{sgn}(\theta_i)\sqrt{c_i}$, and
Equation~(\ref{eq:exact-gap}) reads
\begin{equation}
W_A(\varepsilon)-W_H(\varepsilon)
=\sum_{i=1}^d c_i\Big(\frac{1}{\omega_{H,i}}-\frac{1}{\omega_{A,i}}\Big),
\qquad \omega_{g,i}=(\Omega_g)_{ii},
\label{eq:workload-precision-gap}
\end{equation}
with $\varepsilon<\varepsilon_*$. This isolates the source of the reversal -- precision losses on expensive attributes can outweigh precision gains on inexpensive ones, and the rubric weights drop out.

\paragraph{A two-attribute instance.}
Consider $K=3$ reviewers and two attributes, with
$\theta=(1,1)^\top$, $\Lambda=10I$, $\Sigma=3I$,
$
T_D=\diag(1/3,1)$, and $
\Sigma_D=\diag(1/2,2/3).
$
We use unmodified AI drafts, $E=0$, and attribute-specific
assessments with costs $c=(1,25)^\top$.
The second attribute may represent the correctness of a
technical argument that the AC must reconstruct, making it
substantially more costly to assess.

Figure~\ref{fig:one}(a) illustrates the reversal. Assisted reports improve both individual accuracy and the report-only estimate of overall quality, yet increase the AC's minimum workload. 
The panel gains information about the inexpensive attribute but loses it on the expensive one, and the resulting saving on the first attribute is outweighed by the additional cost of assessing the second.
As a result, reaching the same target requires $48\%$ more AC work than human-only reviewing. 
Figure~\ref{fig:one}(b) previews the remedy.
Independent judgment with a weight of only $10\%$, on the
expensive attribute alone, brings the AC's workload below the human-only benchmark. In the next section, we characterize how much independent judgment is needed, and where.

\section{Limited Reviewer Input Can Repair the Panel}
\label{sec:effort-repair}

In this section, we show that a limited
contribution of independent judgment suffices to remove the additional burden. We now vary the input matrix $E$ while keeping the primitive
covariances $T_D$, $\Sigma_D$, and $\Sigma$ fixed, and write
$\Omega_A(E)$ and $W_A(\varepsilon;E)$ to make this dependence explicit. Consider first the uniform path $E=eI$, $0\le e\le1$.
With $\Omega_D:=T_D+\Sigma_D/K$ the covariance of the mean AI draft,
\begin{equation}
\Omega_A(E)=(I-E)\,\Omega_D\,(I-E)^\top+E\,\Omega_H\,E^\top=(1-e)^2\,\Omega_D+e^2\,\Omega_H ,
\label{eq:uniform-effort-covariance}
\end{equation}
whose derivative at $e=0$ is $-2\Omega_D\prec0$. Therefore a small independent contribution reduces draft error to first order, while human error enters only at second order.
How much independent judgment is enough depends on how much noisier the drafts' panel can be than the human-only panel in any direction,
$
r:=\max_{u\ne0}\frac{u^\top\Omega_D\,u}{u^\top\Omega_H\,u}
=\lambda_{\max}\big(\Omega_H^{-1/2}\Omega_D\Omega_H^{-1/2}\big).
$
We compare it with two individual-level ratios,
\begin{equation*}
\kappa:=\lambda_{\max}\big(\Sigma^{-1/2}(T_D+\Sigma_D)\Sigma^{-1/2}\big),
\qquad
\rho:=\lambda_{\max}\big(\Sigma^{-1/2}T_D\Sigma^{-1/2}\big),
\end{equation*}
the error of a single draft, and of its shared component, relative to
a human-only report.
 
\begin{theorem}
\label{thm:effort-threshold}
Let $e_H:=(r-1)_+/(r+1)$. For $e\in[0,1]$, the following are
equivalent: (a) $e\ge e_H$; (b)
$W_A(\varepsilon;eI)\le W_H(\varepsilon)$ for every rubric, assessment
menu, positive cost vector, and target $\varepsilon>0$. Moreover,
\begin{equation}
\frac{(K\rho-1)_+}{K\rho+1}
\ \le\ e_H\ \le\
\frac{\big(\kappa+(K-1)\rho-1\big)_+}{\kappa+(K-1)\rho+1}.
\label{eq:effort-rho-bound}
\end{equation}
\end{theorem}
 
Thus $e_H$ is exactly the smallest uniform input level under which assisted reviewing requires no more AC work than human-only reviewing
for every rubric, assessment menu, cost vector, and target; below it,
some assessment problem requires more.
Equation~(\ref{eq:effort-rho-bound}) reads the threshold off
individual-level quantities. 
Aggregation removes independent error
but not shared error, so $K-1$ additional drafts add a penalty $(K-1)\rho$ that averaging cannot reduce, against which stands the drafts' individual accuracy margin $1-\kappa$. 
No input is needed
when the margin covers the penalty, $(K-1)\rho\le1-\kappa$.
Conversely, once $\rho>1/K$, some input level is necessary no matter how accurate the drafts are otherwise.

If the unmodified drafts improve on human-only reports,
$T_D+\Sigma_D\prec\Sigma$, then $\rho\le\kappa<1$, so the upper bound in Equation~(\ref{eq:effort-rho-bound}) is at most
$(K-1)\rho/(2+(K-1)\rho)$; for $K=3$ this is $\rho/(1+\rho)\leq\min\{1/2,\rho\}$.  
The required uniform input level is therefore small whenever the shared error is a small share of human-report error ($\rho$ is small) at $K=3$.
In the instance of Section~\ref{sec:verification-paradox}, $\kappa=5/9$,
$\rho=1/3$, and $e_H=1/10$ attains the upper bound. 
 
Theorem~\ref{thm:effort-threshold} restores precision in every
direction, which a guarantee over all assessment problems requires.
For a given rubric, assessment menu, and costs, however,
Theorem~\ref{thm:verification-paradox} shows that for targets below $\varepsilon_*$ only the precision along the direction $w^*$ enters the workload gap. 
Applied with $\Omega_A(E)$ in place of $\Omega_A$, and writing $\varepsilon_*(E)$ for the corresponding
threshold, it gives, for $0<\varepsilon<\varepsilon_*(E)$,
\begin{equation}
W_A(\varepsilon;E)-W_H(\varepsilon)
=W_0\,w^{*\top}\big(\Omega_H^{-1}-\Omega_A(E)^{-1}\big)w^* ,
\label{eq:effort-exact-gap}
\end{equation}
because $W_0$ and $w^*$ do not depend on the panel. Assisted
reviewing with input level $E$ therefore needs no more AC work than human-only reviewing at such targets if and only if
$w^{*\top}\Omega_A(E)^{-1}w^*\ge w^{*\top}\Omega_H^{-1}w^*$: only the
precision along $w^*$ has to be restored. Along the uniform path, let $e_W$ be the least input level beyond which this assessment problem's excess workload stays removed,
\begin{equation}
e_W:=\min\big\{e\in[0,1]:\
w^{*\top}\Omega_A(e'I)^{-1}w^*\ge w^{*\top}\Omega_H^{-1}w^*
\ \text{for all } e'\in[e,1]\big\}.
\label{eq:workload-effort-threshold}
\end{equation}

\begin{proposition}
\label{cor:ac-specific-threshold}
Under the hypotheses of Theorem~\ref{thm:verification-paradox}, every
uniform input level $e\ge e_W$ gives
$W_A(\varepsilon;eI)\le W_H(\varepsilon)$ for all targets below
$\varepsilon_*(eI)$, and $e_W\le e_H$.
\end{proposition}

Restoring precision along one direction can cost less than restoring it in every direction. In the instance of
Section~\ref{sec:verification-paradox}, $e_W\approx0.07$ on the uniform path, against $e_H=1/10$. 
The proof is in Appendix~\ref{app:effort-proof}.

\paragraph{Where should reviewers add input?}
Attribute-specific input can leave attributes on which the panel is already informative untouched. Suppose the primitive covariances are
diagonal with entries $\sigma_i=\Sigma_{ii}$, $\tau_i=(T_D)_{ii}$, and
$\gamma_i=(\Sigma_D)_{ii}$, so that $\omega_{D,i}=\tau_i+\gamma_i/K$
and $\omega_{A,i}(E)=(1-e_i)^2\omega_{D,i}+e_i^2\omega_{H,i}$. For
attribute-specific assessments ($L=d$ and task $i$ measures attribute $i$), Equation~(\ref{eq:effort-exact-gap})
becomes
\begin{equation}
W_A(\varepsilon;E)-W_H(\varepsilon)
=\sum_{i=1}^d c_i\Big(\frac{1}{\omega_{H,i}}
-\frac{1}{(1-e_i)^2\omega_{D,i}+e_i^2\omega_{H,i}}\Big).
\label{eq:effort-exact-gap-diagonal}
\end{equation}
Equation~(\ref{eq:effort-exact-gap-diagonal}) is linear in the costs,
so the excess workload is removed for every cost vector if and only
if each term is nonpositive, that is,
$(1-e_i)^2\omega_{D,i}+e_i^2\omega_{H,i}\le\omega_{H,i}$ for every
$i$, which solves to
\begin{equation*}
e_i\ \ge\ e_{H,i}:=\frac{(r_i-1)_+}{r_i+1},
\qquad
r_i:=\frac{\omega_{D,i}}{\omega_{H,i}}=\frac{K\tau_i+\gamma_i}{\sigma_i}.
\end{equation*}
Let $E_H:=\diag(e_{H,1},\ldots,e_{H,d})$. It is the smallest repair,
adds input only on attributes with $r_i>1$. The uniform threshold is its largest
entry, $e_H=\max_i e_{H,i}$.

In the instance of Section~\ref{sec:verification-paradox},
$E_H=\diag(0,1/10)$. A weight of one tenth on the costly attribute alone restores dominance, removes the excess workload (Figure~\ref{fig:one}(b)),
and for this specific assessment problem about $0.08$ already suffices. A little independent judgment, placed where the shared error
concentrates and verification is costly, is enough to reduce the
AC's workload, here to below the human-only benchmark.

The analysis above takes the AC to know $E$ and the model parameters, which does not hold in reality. The main conclusion does not depend on this. Appendix~\ref{app:unknown-input} shows that once reviewer input meets the threshold, an AC who knows neither $E$ nor the error structure of the AI drafts, and treats assisted reports as human-only reports, needs no more than the human-only workload. Appendix~\ref{app:reviewer-cost} extends the analysis to costly reviewer input, and Appendix~\ref{app:optimal-input} characterizes the input that minimizes the AC's workload.

\section{Experiments}
\label{sec:review-experiments}
In this section, we examine the paradox of Section~\ref{sec:verification-paradox} and the remedy of Section~\ref{sec:effort-repair} using an expert-annotated review dataset and a simulated AC. Appendix~\ref{app:exp_detail} gives the experimental details, and Appendix~\ref{app:correspondence} lists how each measurement corresponds to a quantity in the model.

\subsection{Setup}
\label{sec:review-experiment-setting}

\paragraph{Dataset and data processing.}
We use the expert-annotated dataset \textsc{PeerReview Bench}
\citep{kim2026limits}.\footnote{Dataset release:
\url{https://huggingface.co/datasets/prometheus-eval/peerreview-bench}.}
The dataset contains human and AI reviews of Nature-family papers, with individual review items annotated by domain experts for correctness,
significance, and sufficiency of evidence.
We focus on the authors' \emph{fully positive} (FP) criterion: an item is
fully positive  if it is rated correct, significant,
and supported by sufficient evidence, that is, positive on all three dimensions.
An FP item is thus an expert-certified assessment of one important aspect of the paper, and the FP rate of a report is our measure of individual report accuracy, the counterpart of Assumption~\ref{ass:individual}.
For example, one FP item on a clinical risk-prediction paper points out that the model uses predictors recorded up to the diagnosis date that would not be available at prediction time, a temporal leakage that invalidates the paper's primary prediction task.
Our analysis uses a subset of 54 evaluation papers, each with three human reviews and three released AI reviews, one each from GPT-5.2, Claude Opus 4.5, and Gemini 3.0 Pro.

Because the AI reviewers were instructed to produce at most five significant review items, we apply the same cap to human reports, using \texttt{gpt-6-sol} to select five items from longer reports. We denote the capped human-authored reports by $H$ and the released AI reports by $A$; the latter stand for the draft-dominated endpoint $E=0$ of assisted reviewing. On average, $H$ and $A$ contain 4.36 and 4.24 items. See Appendix~\ref{app:exp_detail} for details.

\paragraph{Human-informed revision.}
We denote a constructed human-informed revision by $M_\alpha$.
A \texttt{gpt-6-sol} editor receives one AI draft and a uniformly sampled subset containing a fraction $\alpha$ of a paired human review's items. We consider exposure fractions
$\alpha\in\{0.25,0.50\}$. Starting from the AI draft, the editor selects at most five original items from the draft and the sampled human items, aiming to retain substantive concerns. It can retain, replace, or append items, but cannot rewrite them or introduce new claims.
The resulting review therefore preserves the original expert annotations of each selected item.
The exposure fraction is our proxy for the reviewer's input weight $E$ in Section~\ref{sec:effort-repair}. It fixes how much independent human assessment is available to the human-informed revision $M_\alpha$.

\paragraph{Simulated AC assessments and workload measure.}
For each paper, we group items from the three human reports and three AI reports according to whether they express the same specific concern. Each panel includes three reports, and exposes only its own items within these groups.
An item group corresponds to one aspect of the paper, which may involve one or several attributes $x_i$ in the model, and an FP item in the group is an accurate assessment of that aspect.
We measure FP coverage by $N_{\mathrm{FP}}$, the number of distinct FP concerns in the panel, which we read as the amount of important information the panel carries.
Let $N_{\mathrm{FP},j}$ denote the corresponding count within report $j$. We define cross-report repetition loss as
$
L_{\mathrm{FP}}
=
\sum_{j=1}^{3} N_{\mathrm{FP},j}
-
N_{\mathrm{FP}}.
$
Repetition is the observable proxy of the shared error. Reports that share an error tend to raise the same concerns and to miss the same ones.

We use \texttt{gpt-6-sol} to rank the visible groups, one representative item per group, and then simulate an AC inspecting these representative items in the resulting order. Each inspection is an assessment task at unit cost that settles one concern, and we assume the AC at least needs to confirm three FP concerns (Appendix~\ref{app:exp-reports} explains this choice); this target plays the role of the reliability target $\varepsilon$.
We report $FP_5$, the number of FP concerns among the AC's first five selections, the information obtained at a fixed cost. 
To characterize inspection burden, let $\mathrm{pos}_3$ denote the first ranking position at which three FP concerns have been encountered, with $\mathrm{pos}_3=\infty$ if the panel never supplies three. 
Since each review contains at most 5 items, we consider $R_3=\min\{\mathrm{pos}_3,15\}$, the inspection cost of reaching the target, which corresponds to $W_g(\varepsilon)$. 
We report the mean of $R_3$ across papers as a measure of restricted inspection burden, together with its confidence interval.

\subsection{Results}

\begin{figure}[t]
\centering
\includegraphics[width=\linewidth]{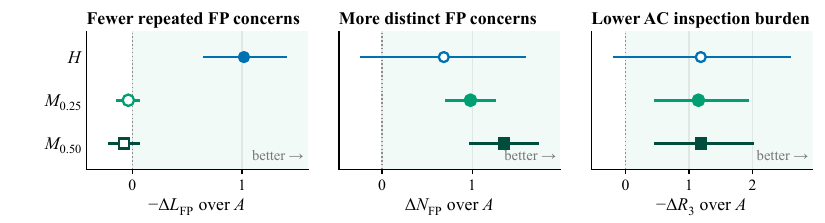}
\caption{\textbf{Improvement over the AI-draft panel $A$.}
Each row compares a three-review panel with $A$; $\Delta$ denotes the row's panel minus $A$, with signs chosen so that positive values are improvements. Filled markers indicate 95\% confidence interval excludes zero. }
\label{fig:empirical}
\vspace{-1em}
\end{figure}

\paragraph{Better reports, while more AC workload.} 
AI reports have a numerically higher individual FP fraction than human reports, but their FP concerns are significantly more repeated across reviewers.
As shown in Table~\ref{tab:individual-quality-ac-workload} and the top row of Figure~\ref{fig:empirical}, panel-level point estimates favor human reports. Human panels provide broader distinct FP coverage $N_{\mathrm{FP}}$, yield more FP items among the AC's first five selections $FP_5$,
and incur lower restricted inspection burden $R_3$.
This pattern is consistent with the phenomenon
highlighted by the theory -- individually useful reports need not supply
complementary information that makes the AC's task easier.

\providecommand{\reviewcell}[3]{
  \shortstack[c]{$#1$\\[1pt]$[#2,#3]$}}
\providecommand{\reviewpair}[2]{
  \shortstack[c]{$#1$\\[1pt]$#2$}}

\begin{table}[t]
\caption{\textbf{Individual review quality, panel coverage, and AC workload.}
Each cell reports an estimate with its pointwise 95\% paper-bootstrap
confidence interval below. Bold estimates have pointwise confidence intervals excluding zero.}
\label{tab:individual-quality-ac-workload}
\begin{center}
\setlength{\tabcolsep}{3pt}
\renewcommand{\arraystretch}{1.15}
\begin{tabular*}{\linewidth}{@{\extracolsep{\fill}}lccccc@{}}
\toprule
& Individual report
& \multicolumn{4}{c}{Three-review panel} \\
\cmidrule(lr){2-2}\cmidrule(lr){3-6}
Report / panel
& FP rate (\%) $\uparrow$
& $N_{\mathrm{FP}}\uparrow$
& $L_{\mathrm{FP}}\downarrow$
& $FP_5\uparrow$
& $R_3\downarrow$ \\
\midrule
\reviewpair{H}{}
& \reviewcell{54.10}{47.62}{60.39}
& \reviewcell{6.13}{5.30}{6.94}
& \reviewcell{0.24}{0.13}{0.35}
& \reviewcell{3.11}{2.74}{3.48}
& \reviewcell{6.28}{5.20}{7.48} \\
\addlinespace[4pt]
\reviewpair{A}{}
& \reviewcell{60.30}{51.95}{68.47}
& \reviewcell{5.44}{4.54}{6.37}
& \reviewcell{1.26}{0.91}{1.65}
& \reviewcell{2.74}{2.28}{3.20}
& \reviewcell{7.46}{6.13}{8.83} \\
\midrule
\reviewpair{H-A}{}
& \reviewcell{-6.20}{-14.82}{2.38}
& \reviewcell{+0.69}{-0.24}{1.59}
& \reviewcell{\mathbf{-1.02}}{-1.41}{-0.65}
& \reviewcell{+0.37}{-0.15}{0.89}
& \reviewcell{-1.19}{-2.61}{0.20} \\
\bottomrule
\end{tabular*}
\end{center}
\end{table}

\paragraph{Limited human input improves downstream review outcomes significantly.}
From Figure~\ref{fig:empirical} and Table~\ref{tab:human-input-ac-workload}, we know human-informed revisions increase distinct FP coverage and reduce restricted inspection burden relative to AI-only panels at both exposure levels.
At 25\% exposure, the revisions add approximately one distinct FP concern per panel and reduce mean $R_3$ by 1.15 positions.
The same qualitative pattern holds at 50\% exposure.
Workload differences between human-informed and human-only panels are small in point estimates.

Taken together, our theoretical and empirical findings highlight
the importance of designing mechanisms that encourage reviewers
to examine AI-generated assessments and contribute independent
observations, as even limited human input can substantially
reduce downstream AC workload.
The ICLR 2027 policy already takes a related approach. It permits AI assistance while requiring reviewers using AI to disclose their original assessments and AI interactions
\citep{iclr2027}.

\begin{table}[t]
\caption{\textbf{Human-informed revisions: individual quality and panel outcomes.}
Entries are paired with 95\% bootstrap confidence intervals below.
Bold estimates have pointwise confidence intervals excluding zero.}
\label{tab:human-input-ac-workload}
\begin{center}
\setlength{\tabcolsep}{1.5pt}
\renewcommand{\arraystretch}{1.15}
\begin{tabular*}{\linewidth}{@{\extracolsep{\fill}}clccccc@{}}
\toprule
& & Individual report
& \multicolumn{4}{c}{Three-review panel} \\
\cmidrule(lr){3-3}\cmidrule(lr){4-7}
$\alpha$
& \shortstack[l]{Report / panel}
& \shortstack{$\Delta$ FP rate (\%)}
& $\Delta N_{\mathrm{FP}}$
& $\Delta L_{\mathrm{FP}}$
& $\Delta FP_5$
& $\Delta R_3$ \\
\midrule
$0.25$
& \reviewpair{M_\alpha-A}{}
& \reviewcell{+1.88}{-0.25}{3.93}
& \reviewcell{\mathbf{+0.98}}{0.70}{1.26}
& \reviewcell{+0.04}{-0.07}{0.15}
& \reviewcell{+0.15}{0.00}{0.30}
& \reviewcell{\mathbf{-1.15}}{-1.94}{-0.44} \\
\addlinespace[4pt]
& \reviewpair{H-M_\alpha}{}
& \reviewcell{\mathbf{-8.08}}{-15.43}{-0.98}
& \reviewcell{-0.30}{-1.11}{0.50}
& \reviewcell{\mathbf{-1.06}}{-1.41}{-0.70}
& \reviewcell{+0.22}{-0.24}{0.69}
& \reviewcell{-0.04}{-1.09}{1.00} \\
\midrule
$0.50$
& \reviewpair{M_\alpha-A}{}
& \reviewcell{+2.65}{-0.41}{5.77}
& \reviewcell{\mathbf{+1.35}}{0.96}{1.74}
& \reviewcell{+0.07}{-0.07}{0.22}
& \reviewcell{+0.20}{-0.02}{0.44}
& \reviewcell{\mathbf{-1.19}}{-2.02}{-0.44} \\
\addlinespace[4pt]
& \reviewpair{H-M_\alpha}{}
& \reviewcell{\mathbf{-8.85}}{-15.44}{-2.49}
& \reviewcell{-0.67}{-1.43}{0.09}
& \reviewcell{\mathbf{-1.09}}{-1.50}{-0.72}
& \reviewcell{+0.17}{-0.28}{0.61}
& \reviewcell{0.00}{-0.98}{1.02} \\
\bottomrule
\end{tabular*}
\end{center}
\end{table}

\section{Conclusion}

In this paper, we develop a Bayesian framework showing that AI-assisted reports can be individually more accurate yet increase AC workload at a fixed reliability target, and that limited independent reviewer judgment can prevent this increase. Semi-synthetic experiments using expert-annotated reviews provide evidence consistent with these theoretical findings.
Our analysis has limitations. The model assumes a Gaussian error structure. In the experiment, the AC is simulated and every inspection is counted at unit cost, although verification costs differ across concerns and across ACs. The experiment uses 54 papers, so the differences in inspection burden between human and AI panels are consistent in direction with the theory but not statistically significant, though the effect of limited human input is.
Future work could incorporate heterogeneous expertise and mechanism design for reviewer incentives, and evaluate workload in real review processes with larger samples.

\newpage

\subsection*{AI use statement}

We used generative AI tools to assist with writing code, word polishing, literature search and comprehension, and the presentation of mathematical expressions. We also used generative AI tools to construct semi-synthetic experimental conditions and perform model-based review-item selection, grouping, and ranking. The models and prompts used in these experiments are documented in Appendix \ref{app:exp_detail}. We take full responsibility for the final content of this work, including all AI-assisted text, claims, code, and experimental artifacts.

\subsection*{Ethics statement}
This study uses existing, publicly released peer-review data and does not involve recruiting new human participants. 
Our work aims to provide insights for the design of responsible AI-assisted peer-review processes.

\subsection*{Reproducibility statement}
The experimental code is provided in the supplementary material. Appendix \ref{app:exp_detail} documents the data processing procedures, model configurations, and prompts used to construct and evaluate the semi-synthetic review panels.

\bibliography{iclr2027_conference}
\bibliographystyle{iclr2027_conference}

\appendix
\section{Proofs for Section~ \ref{sec:model}}
\subsection{Derivation of the Posterior Updates}
\label{app:posterior-updates}

In this subsection, we derive the posterior distributions before and after the AC's additional assessments. 

\paragraph{Information in the panel mean.}
Under the assisted reports setting,
$$
\bar Y^A=x+\beta+
\frac{1}{K}\sum_{j=1}^K\widetilde\epsilon_j.
$$
Independence of the shared and reviewer-specific errors gives
$\bar Y^A\mid x\sim\Normal(x,T+\SA/K)$.
Similarly, $\bar Y^H\mid x\sim\Normal(x,\Sigma/K)$.
This establishes Equation~(\ref{eq:omega}).

The centered assisted reports satisfy
$$
Y_j^A-\bar Y^A
=\widetilde\epsilon_j-
\frac{1}{K}\sum_{r=1}^K\widetilde\epsilon_r.
$$
For each $j$, this difference has zero covariance with $x$, and
$$
\operatorname{Cov}(Y_j^A-\bar Y^A,\bar Y^A)
=\frac{\SA}{K}-\frac{\SA}{K}=0.
$$
All variables are jointly Gaussian. Consequently, the entire
collection $(Y_j^A-\bar Y^A)_{j=1}^K$ is independent of
$(x,\bar Y^A)$. The same argument applies to human-only reports,
with $\SA$ replaced by $\Sigma$.

Observing the full panel is equivalent to observing its mean
and the centered reports.
Because the centered reports are independent of $(x,\bar Y^g)$,
they provide no additional information about $x$ conditional
on $\bar Y^g$.
Thus $\bar Y^g$ is a sufficient statistic for $x$, and,
for $g\in\{H,A\}$,
$$
p(x\mid Y_1^g,\ldots,Y_K^g)
=
p\bigl(x\mid\bar Y^g,(Y_j^g-\bar Y^g)_{j=1}^K\bigr)
=
p(x\mid\bar Y^g).
$$

Combining $\bar Y^g\mid x\sim\Normal(x,\Omega_g)$ with the prior
$x\sim\Normal(m_0,\Lambda)$ gives
\[
\begin{aligned}
\log p(x\mid\bar Y^g)
={}&-\frac12(x-m_0)^\top\Lambda^{-1}(x-m_0)-\frac12(\bar Y^g-x)^\top
\Omega_g^{-1}(\bar Y^g-x)+C,
\end{aligned}
\]
where $C$ does not depend on $x$.
Completing the square yields
\[
\begin{aligned}
x\mid Y_1^g,\ldots,Y_K^g\sim\Normal(m_g,V_g), \quad 
V_g=(\Lambda^{-1}+\Omega_g^{-1})^{-1},
\quad m_g=V_g\bigl(\Lambda^{-1}m_0+
\Omega_g^{-1}\bar Y^g\bigr),
\end{aligned}
\]
as stated in Equation~(\ref{eq:initial-v}).
In particular, the posterior mean and variance of $q=\theta^\top x$
are $\theta^\top m_g$ and $\theta^\top V_g\theta$, respectively.

\paragraph{Posterior after additional assessments.}
Fix an allocation $t\in\mathbb{R}_+^L$.
Let $\mathcal F_g(t)$ denote the information generated by the
submitted reports and the measurements $Z_\ell$ for which
$t_\ell>0$. Tasks with zero allocation contribute no observation.
By independence of the measurement errors,
\[
\begin{aligned}
\log p(x\mid\mathcal F_g(t))
={}&-\frac12(x-m_g)^\top V_g^{-1}(x-m_g)-\frac12\sum_{\ell:t_\ell>0}
t_\ell(Z_\ell-a_\ell^\top x)^2+C_t,
\end{aligned}
\]
where $C_t$ does not depend on $x$.
Completing the square again gives
\[
\begin{aligned}
x\mid\mathcal F_g(t)&\sim\Normal(m_g(t),V_g(t)),
V_g(t)=\left(V_g^{-1}+\sum_{\ell=1}^L
t_\ell a_\ell a_\ell^\top\right)^{-1}, \\
&
m_g(t)=V_g(t)\left(V_g^{-1}m_g+
\sum_{\ell:t_\ell>0}t_\ell a_\ell Z_\ell\right).
\end{aligned}
\]
For any square-integrable estimator $\widehat q$ based on
$\mathcal F_g(t)$, the conditional squared-error decomposition is
\[
\mathbb E\!\left[(\widehat q-q)^2\mid\mathcal F_g(t)\right]
=\bigl(\widehat q-\theta^\top m_g(t)\bigr)^2
+\theta^\top V_g(t)\theta.
\]
The posterior mean $\theta^\top m_g(t)$ therefore minimizes
posterior mean-squared error, and its risk is
$\theta^\top V_g(t)\theta$, establishing
Equation~(\ref{eq:posterior-update}).
For fixed $t$, the covariance $V_g(t)$ does not depend on the
observed reports or measurement values, so the unconditional
mean-squared error of this estimator has the same value.
Taking $t=0$ also establishes optimality of the reports-only
estimator $\theta^\top m_g$.

Since $\Lambda\succ0$ and $\Omega_g\succ0$, we have $V_g\succ0$.
Consequently, $V_g(t)$ is well defined for every nonnegative
allocation.

\subsection{Proof of Proposition~\ref{prop:operational}}
\label{app:operational-proof}

\begin{proof}
Fix $g\in\{H,A\}$ and an attainable target $\varepsilon>0$.
Consider any feasible sequential policy with finite expected cost;
policies with infinite expected cost cannot improve the benchmark.
Let $N<\infty$ almost surely be its number of measurements, and let
$\ell_n$ and $s_n>0$ be the task and effort selected at step $n$.
Each new measurement follows the stated model using a fresh
independent standard Gaussian noise draw scaled by $s_n^{-1/2}$.
Define the cumulative effort and total cost by
\[
\tau_\ell=\sum_{n=1}^N s_n\mathbf 1\{\ell_n=\ell\},
\qquad \tau=(\tau_1,\ldots,\tau_L),
\qquad \cost=\sum_{\ell=1}^L c_\ell\tau_\ell.
\]
Since every $c_\ell>0$, finite expected cost implies
$\mathbb E[\tau_\ell]<\infty$ for every task.

Let $\mathcal F_N$ denote the complete observed history at stopping.
Because task selection, effort allocation, and stopping depend only
on observed information and independent randomization, their
likelihood factors do not depend on $x$ once this history is fixed.
The posterior calculation in
Appendix~\ref{app:posterior-updates} therefore applies to the
stopped history, with precision contributions accumulated across
measurements:
\[
\operatorname{Cov}(x\mid\mathcal F_N)
=\left(V_g^{-1}+\sum_{\ell=1}^L
\tau_\ell a_\ell a_\ell^\top\right)^{-1}
=V_g(\tau).
\]
By the posterior-mean optimality established in the same appendix,
any feasible final estimator satisfies
\[
\mathbb E[\risk_g(\tau)]
\le\mathbb E[(\widehat q-q)^2]
\le\varepsilon.
\]

The risk $\risk_g(t)$ is convex in $t$. Indeed,
\[
\risk_g(t)=\sup_{v\in\mathbb R^d}
\left\{
2\theta^\top v-v^\top V_g^{-1}v
-\sum_{\ell=1}^L t_\ell(a_\ell^\top v)^2
\right\}
\]
expresses it as a supremum of affine functions of $t$.
Jensen's inequality then gives
\[
\risk_g(\mathbb E[\tau])
\le\mathbb E[\risk_g(\tau)]
\le\varepsilon.
\]
Thus the deterministic allocation $\bar t=\mathbb E[\tau]$
is feasible and has the same cost as the policy's expected cost:
\[
W_g(\varepsilon)
\le\sum_{\ell=1}^L c_\ell\bar t_\ell
=\mathbb E[\cost].
\]

Conversely, an optimal deterministic allocation $t^\star$ exists:
the feasible set is nonempty and closed, and positive costs make
its bounded-cost sublevel sets compact.
Implementing $t^\star$ requires at most one measurement per task
and hence stops after at most $L$ measurements.
By Appendix~\ref{app:posterior-updates}, the resulting posterior
mean of $q$ has unconditional mean-squared error
$\risk_g(t^\star)\le\varepsilon$.
Its cost is $W_g(\varepsilon)$, so the lower bound is attained.
\end{proof}

\section{Proofs for Section~\ref{sec:verification-paradox}}
\label{app:verification-paradox}

\subsection{Preliminaries}
\label{app:prelim}

Throughout, $J(t)=\sum_{\ell=1}^L t_\ell a_\ell a_\ell^\top$ for
$t\in\mathbb{R}^L_+$, and
\[
P_g:=\Lambda^{-1}+\Omega_g^{-1}=V_g^{-1},\quad
\Gamma:=\Omega_H^{-1}-\Omega_A^{-1}=P_H-P_A,
\]
$$
w_g(t):=(P_g+J(t))^{-1}\theta=V_g(t)\theta,\quad
\risk_g(t)=\theta^\top w_g(t),
$$
where the last two identities are Equation~(\ref{eq:posterior-update}).

\paragraph{Positive definiteness.}
$\Omega_H=\Sigma/K\succ0$. For $\Omega_A=T+\SA/K$, note that
$\SA=(I-E)\Sigma_D(I-E)+E\Sigma E\succ0$: for $v\ne0$,
\[
v^\top\SA v=\big((I-E)v\big)^\top\Sigma_D\big((I-E)v\big)
+(Ev)^\top\Sigma(Ev)>0,
\]
because $E$ is diagonal with entries in $[0,1]$, so $(1-e_i)v_i$ and
$e_iv_i$ cannot both vanish at a coordinate with $v_i\ne0$. Hence
$\Omega_A\succ0$ and $P_g\succ0$ for $g\in\{H,A\}$. Since inversion
reverses the Loewner order on positive definite matrices,
\begin{equation}
\Omega_A\preceq\Omega_H
\quad\Longleftrightarrow\quad
\Omega_A^{-1}\succeq\Omega_H^{-1}
\quad\Longleftrightarrow\quad
\Gamma\preceq0 .
\label{eq:app-dominance-forms}
\end{equation}

\paragraph{Three facts about the risk.}
First, $\risk_g$ is convex on $\mathbb{R}^L_+$, being the supremum
$\sup_{v\in\mathbb{R}^d}\{2\theta^\top v-v^\top P_gv-\sum_\ell t_\ell(a_\ell^\top v)^2\}$
of affine functions of $t$ (Appendix~\ref{app:operational-proof}).
Second, $\risk_g$ is nonincreasing in every coordinate, because $J(t)$
is nondecreasing in the Loewner order and inversion reverses it. Third,
differentiating the inverse,
\begin{equation}
\frac{\partial\risk_g}{\partial t_\ell}(t)
=-\theta^\top(P_g+J(t))^{-1}a_\ell a_\ell^\top(P_g+J(t))^{-1}\theta
=-\big(a_\ell^\top w_g(t)\big)^2 .
\label{eq:risk-gradient}
\end{equation}
Finally, if $J(t)\succ0$ for some $t\ge0$, then
$(P_g+sJ(t))^{-1}\preceq(sJ(t))^{-1}\to0$ as $s\to\infty$, so
$\risk_g(st)\to0$ and $W_g(\varepsilon)<\infty$ for every
$\varepsilon>0$; the minimum in the definition of $W_g(\varepsilon)$ is
then attained, as shown in Appendix~\ref{app:operational-proof}.

\subsection{Proof of Proposition~\ref{prop:dominance}}
\label{app:dominance}

\begin{lemma}[Exhausting all but one direction]
\label{lem:exhaust}
Let $\Psi\succ0$, let $\nu\in\mathbb{R}^d$ with $\|\nu\|=1$, and let
$B_\perp\in\mathbb{R}^{(d-1)\times d}$ have orthonormal rows orthogonal to
$\nu$. Then for every $\theta$, the map
$s\mapsto\theta^\top(\Psi+sB_\perp^\top B_\perp)^{-1}\theta$ is nonincreasing on
$[0,\infty)$ and converges to $(\theta^\top\nu)^2/(\nu^\top \Psi\nu)$ as
$s\to\infty$.
\end{lemma}

\begin{proof}
Monotonicity holds because $\Psi+sB_\perp^\top B_\perp$ is nondecreasing in $s$. For
the limit, let $Q=[B_\perp^\top\ \ \nu]$, an orthogonal matrix, and write
$\Psi_{11}=B_\perp\Psi B_\perp^\top$, $\psi_{12}=B_\perp\Psi\nu$, $\psi_{22}=\nu^\top \Psi\nu>0$. Then
\[
Q^\top(\Psi+sB_\perp^\top B_\perp)Q=
\begin{pmatrix} \Psi_{11}+sI & \psi_{12}\\ \psi_{12}^\top & \psi_{22}\end{pmatrix}.
\]
By the block inverse formula, the $(2,2)$ entry of the inverse is
$\big(\psi_{22}-\psi_{12}^\top(\Psi_{11}+sI)^{-1}\psi_{12}\big)^{-1}\to \psi_{22}^{-1}$,
the $(1,2)$ block is $-(\Psi_{11}+sI)^{-1}\psi_{12}$ times that entry and
tends to $0$, and the $(1,1)$ block
$\big(\Psi_{11}+sI-\psi_{12}\psi_{22}^{-1}\psi_{12}^\top\big)^{-1}$ tends to $0$.
Hence $(\Psi+sB_\perp^\top B_\perp)^{-1}\to\nu\nu^\top/(\nu^\top \Psi\nu)$.
\end{proof}

\begin{proof}[Proof of Proposition~\ref{prop:dominance}]
Fix $\theta\ne0$.

\emph{Dominance implies $W_A\le W_H$.} If $\Omega_A\preceq\Omega_H$,
then $\Omega_A^{-1}\succeq\Omega_H^{-1}$ by
Equation~(\ref{eq:app-dominance-forms}), so for every allocation $t\ge0$,
\[
P_A+J(t)\succeq P_H+J(t),
\qquad\text{hence}\qquad
V_A(t)\preceq V_H(t)
\quad\text{and}\quad
\risk_A(t)\le\risk_H(t).
\]
Every allocation that is feasible under the human-only protocol is
therefore feasible under the assisted protocol, at the same cost, for
every menu, cost vector, and target. Minimizing the cost gives
$W_A(\varepsilon)\le W_H(\varepsilon)$.

\emph{Failure of dominance is visible to some AC, with finite
workloads.} Suppose $\Omega_A\not\preceq\Omega_H$. By
Equation~(\ref{eq:app-dominance-forms}), $\Gamma=P_H-P_A$ has a positive
eigenvalue, so $U:=\{\nu:\nu^\top\Gamma\nu>0\}$ is a nonempty open cone.
An open set is not contained in the hyperplane $\{\nu:\theta^\top\nu=0\}$,
so we may pick $\nu\in U$ with $\|\nu\|=1$ and $\theta^\top\nu\ne0$.
Membership in $U$ means $\nu^\top P_A\nu<\nu^\top P_H\nu$. Put
\[
\bar\varepsilon_g:=\frac{(\theta^\top\nu)^2}{\nu^\top P_g\nu},
\qquad\text{so that}\qquad \bar\varepsilon_A>\bar\varepsilon_H>0,
\]
and fix a target $\varepsilon\in(\bar\varepsilon_H,\bar\varepsilon_A)$. Let $B_\perp$ be as in
Lemma~\ref{lem:exhaust} and consider the menu consisting of the $d-1$
rows of $B_\perp$, each at cost $1$, together with $a_d=\nu$ at cost $c_0>0$
(if $d=1$, the menu is the single task $a_1=\nu$ at cost $c_0$ and the
limits below are trivial). Its directions span $\mathbb{R}^d$, so both
workloads are finite by Appendix~\ref{app:prelim}.

Under $H$, Lemma~\ref{lem:exhaust} with $\Psi=P_H$ shows that
$\risk_H(s,\ldots,s,0)\downarrow\bar\varepsilon_H<\varepsilon$ as $s\to\infty$, so
some finite $s_0$ is feasible and
$W_H(\varepsilon)\le(d-1)s_0=:\bar W$, a bound that does not involve
$c_0$. Under $A$, let $t\ge0$ be any feasible allocation. Monotonicity of
$\risk_A$ in the first $d-1$ coordinates and Lemma~\ref{lem:exhaust}
with $\Psi=P_A+t_d\nu\nu^\top$, for which
$\nu^\top \Psi\nu=\nu^\top P_A\nu+t_d$, give
\[
\varepsilon\ \ge\ \risk_A(t)\ \ge\
\lim_{s\to\infty}\risk_A(s,\ldots,s,t_d)
=\frac{(\theta^\top\nu)^2}{\nu^\top P_A\nu+t_d}.
\]
Hence $t_d\ge t_0:=(\theta^\top\nu)^2/\varepsilon-\nu^\top P_A\nu$, and
$t_0>0$ because $\varepsilon<\bar\varepsilon_A$. Therefore
$W_A(\varepsilon)\ge c_0t_0$, and choosing $c_0>\bar W/t_0$ yields
$W_H(\varepsilon)\le\bar W<c_0t_0\le W_A(\varepsilon)<\infty$. This
contradicts $W_A(\varepsilon)\le W_H(\varepsilon)$ for every menu, cost
vector, and target, which proves the converse of the proposition and
exhibits the finite-workload instance claimed in the main text.
\end{proof}

\subsection{The design problem}
\label{app:design}

Let $\mathcal D:=\{t\in\mathbb{R}^L:J(t)\succ0\}$, an open convex set,
and $\phi(t):=\theta^\top J(t)^{-1}\theta$ on $\mathcal D$. As in
Appendix~\ref{app:prelim}, $\phi$ is convex and differentiable with
$\partial_\ell\phi(t)=-(a_\ell^\top J(t)^{-1}\theta)^2$. The design
problem in Equation~(\ref{eq:design-problem}) minimizes the linear
function $c^\top t$ over $\mathcal D\cap\mathbb{R}^L_+$ subject to
$\phi(t)\le1$. Throughout this subsection and the next, $\tilde t$ is a
minimizer with $J(\tilde t)\succ0$, as assumed in the main text, and
\[
w^*=J(\tilde t)^{-1}\theta,\qquad W_0=c^\top\tilde t,\qquad
\mathcal S:=\{\ell:\tilde t_\ell>0\}.
\]

\begin{lemma}[Optimality conditions for the design]
\label{lem:design}
\begin{enumerate}[label=(\roman*),leftmargin=*,nosep]
\item $\theta^\top J(\tilde t)^{-1}\theta=1$; equivalently
$\theta^\top w^*=1$.
\item $(a_\ell^\top w^*)^2=c_\ell/W_0$ for $\ell\in\mathcal S$ and
$(a_\ell^\top w^*)^2\le c_\ell/W_0$ for every $\ell$. In particular
$a_\ell^\top w^*\ne0$ on $\mathcal S$, and
$\{a_\ell\}_{\ell\in\mathcal S}$ spans $\mathbb{R}^d$.
\item $w^*$ is the same for every minimizer $\tilde t$ with
$J(\tilde t)\succ0$.
\end{enumerate}
\end{lemma}

\begin{proof}
The point $2\tilde t$ lies in $\mathcal D\cap\mathbb{R}^L_+$ with
$\phi(2\tilde t)=\phi(\tilde t)/2\le\tfrac12<1$, because
$J(2\tilde t)=2J(\tilde t)$ and $\phi(\tilde t)\le1$ by feasibility; so
Slater's condition holds and the Karush--Kuhn--Tucker conditions are
necessary at the minimizer $\tilde t$
\citep[Section 5.5.3]{vandenberghe2004convex}: there exist $\lambda\ge0$ and
$\eta\in\mathbb{R}^L_+$ with
\[
c_\ell-\lambda\,(a_\ell^\top w^*)^2-\eta_\ell=0,\qquad
\eta_\ell\tilde t_\ell=0,\qquad
\lambda\,(\phi(\tilde t)-1)=0,\qquad \ell=1,\ldots,L.
\]
If $\lambda=0$ then $\eta_\ell=c_\ell>0$ for every $\ell$, forcing
$\tilde t=0$ and $J(\tilde t)=0$, a contradiction; so $\lambda>0$ and
$\phi(\tilde t)=1$, which is (i). Multiplying the stationarity
condition by $\tilde t_\ell$ and summing,
\[
W_0=c^\top\tilde t=\lambda\sum_\ell\tilde t_\ell(a_\ell^\top w^*)^2
=\lambda\,w^{*\top}J(\tilde t)w^*=\lambda\,\theta^\top J(\tilde t)^{-1}\theta
=\lambda .
\]
Substituting $\lambda=W_0$ into the stationarity condition gives (ii);
the spanning claim holds because $J(\tilde t)\succ0$ is supported on
$\mathcal S$.

For (iii), let $t^1,t^2$ be two minimizers in
$\mathcal D\cap\mathbb{R}^L_+$, and let $t^s=(1-s)t^1+st^2$ for
$s\in[0,1]$. Each $t^s$ is feasible with cost $W_0$, hence a
minimizer, so $\psi(s):=\phi(t^s)=1$ for every $s$ by (i). With
$\delta=t^2-t^1$ and $w^s=J(t^s)^{-1}\theta$,
\[
\psi''(s)=2\,\big(J(\delta)w^s\big)^\top J(t^s)^{-1}\big(J(\delta)w^s\big)\ge0,
\]
so $\psi\equiv1$ forces $J(\delta)w^s=0$ for every $s$. At $s=0$ this
reads $J(t^2)w^1=J(t^1)w^1=\theta$, whence
$w^1=J(t^2)^{-1}\theta=w^2$.
\end{proof}

\subsection{Full statement and proof of Theorem~\ref{thm:verification-paradox}}
\label{app:theorem-proof}

For $g\in\{H,A\}$ let $\xi_g\in\mathbb{R}^L$ be supported on
$\mathcal S$ and satisfy
\begin{equation}
\sum_{\ell\in\mathcal S}\xi_{g,\ell}\,(a_\ell^\top w^*)\,a_\ell
=P_g\,w^* ,
\label{eq:beta-def}
\end{equation}
the precision the reports already contribute to each verification
task. The linear map
$\xi\mapsto\sum_{\ell\in\mathcal S}\xi_\ell(a_\ell^\top w^*)a_\ell$
from $\mathbb{R}^{\mathcal S}$ to $\mathbb{R}^d$ is onto, because
$a_\ell^\top w^*\ne0$ on $\mathcal S$ and
$\{a_\ell\}_{\ell\in\mathcal S}$ spans $\mathbb{R}^d$ by
Lemma~\ref{lem:design}(ii); so such a vector exists, and it is unique
when $|\mathcal S|=d$ (if $|\mathcal S|>d$, fix any such choice; the
theorem below holds for each). Multiplying Equation~(\ref{eq:beta-def})
on the left by $w^{*\top}$ gives
$\sum_{\ell\in\mathcal S}\xi_{g,\ell}(a_\ell^\top w^*)^2=w^{*\top}P_gw^*>0$,
and $(a_\ell^\top w^*)^2>0$ on $\mathcal S$, so some $\xi_{g,\ell}$ is
positive. The threshold in Theorem~\ref{thm:verification-paradox} is
therefore finite:
\begin{equation}
\varepsilon_*:=\min\big\{\tilde t_\ell/\xi_{g,\ell}:\
g\in\{H,A\},\ \ell\in\mathcal S,\ \xi_{g,\ell}>0\big\}\in(0,\infty),
\label{eq:eps-star}
\end{equation}
the largest target below which every task of the report-free design
receives strictly positive effort under both protocols.

\begin{theorem}[Theorem~\ref{thm:verification-paradox}, full version]
\label{thm:verification-paradox-full}
Fix a menu, positive costs, and a rubric $\theta\ne0$ for which the
infimum in Equation~(\ref{eq:design-problem}) is attained at some
$\tilde t$ with $J(\tilde t)\succ0$. For every
$0<\varepsilon<\varepsilon_*$ and $g\in\{H,A\}$:
\begin{enumerate}[label=(\roman*),leftmargin=*,nosep]
\item the allocation $t^*_g:=\tilde t/\varepsilon-\xi_g$ is optimal,
and it uses exactly the tasks in $\mathcal S$;
\item $W_g(\varepsilon)=W_0/\varepsilon-W_0\,w^{*\top}P_g\,w^*$, which
is Equation~(\ref{eq:exact-workload});
\item after optimal verification, the posterior covariance between $x$
and $q$ is $V_g(t^*_g)\theta=\varepsilon\,w^*$, the same under both
protocols;
\item $W_A(\varepsilon)-W_H(\varepsilon)=W_0\,w^{*\top}\Gamma\,w^*$,
which is Equation~(\ref{eq:exact-gap}).
\end{enumerate}
\end{theorem}

\begin{proof}
Fix $g\in\{H,A\}$ and $0<\varepsilon<\varepsilon_*$.

\emph{Step 1: feasibility and the verification direction.} By the
definition of $\varepsilon_*$,
$t^*_{g,\ell}=\tilde t_\ell/\varepsilon-\xi_{g,\ell}>0$ for
$\ell\in\mathcal S$, while $t^*_{g,\ell}=0$ otherwise. Using
$J(\tilde t)w^*=\theta$ and Equation~(\ref{eq:beta-def}),
\[
\big(P_g+J(t^*_g)\big)\,\varepsilon w^*
=\varepsilon P_g w^*+\sum_{\ell\in\mathcal S}
\big(\tilde t_\ell-\varepsilon\xi_{g,\ell}\big)(a_\ell^\top w^*)\,a_\ell
=\varepsilon P_g w^*+\theta-\varepsilon P_g w^*=\theta .
\]
Hence $w_g(t^*_g)=\varepsilon w^*$, which is (iii), and
$\risk_g(t^*_g)=\theta^\top w_g(t^*_g)=\varepsilon\,\theta^\top w^*=\varepsilon$
by Lemma~\ref{lem:design}(i). In particular $t^*_g$ is feasible.

\emph{Step 2: optimality.} The workload problem
$\min\{c^\top t: t\in\mathbb{R}^L_+,\ \risk_g(t)\le\varepsilon\}$ has a
linear objective and a convex differentiable constraint, so the
Karush--Kuhn--Tucker conditions are sufficient for optimality
\citep[Section 5.5.3]{vandenberghe2004convex}. Take the multiplier
$\mu=W_0/\varepsilon^2$ for the risk constraint. By
Equation~(\ref{eq:risk-gradient}) and Step 1,
\[
\mu\,\big(a_\ell^\top w_g(t^*_g)\big)^2=W_0\,(a_\ell^\top w^*)^2,
\]
which by Lemma~\ref{lem:design}(ii) equals $c_\ell$ for
$\ell\in\mathcal S$, where $t^*_{g,\ell}>0$, and is at most $c_\ell$
for $\ell\notin\mathcal S$, where $t^*_{g,\ell}=0$. With
$\risk_g(t^*_g)=\varepsilon$, these are the KKT conditions, the
multipliers of the sign constraints being
$c_\ell-\mu(a_\ell^\top w_g(t^*_g))^2\ge0$. Thus $t^*_g$ is optimal,
which is (i).

\emph{Step 3: value.} By Lemma~\ref{lem:design}(ii) and
Equation~(\ref{eq:beta-def}),
\[
\sum_{\ell\in\mathcal S}c_\ell\xi_{g,\ell}
=W_0\sum_{\ell\in\mathcal S}(a_\ell^\top w^*)^2\xi_{g,\ell}
=W_0\,w^{*\top}\sum_{\ell\in\mathcal S}\xi_{g,\ell}(a_\ell^\top w^*)a_\ell
=W_0\,w^{*\top}P_g w^* ,
\]
so $W_g(\varepsilon)=c^\top t^*_g=W_0/\varepsilon-W_0\,w^{*\top}P_gw^*$,
which is (ii). Subtracting the two protocols, the common terms cancel,
including the prior precision $\Lambda^{-1}$ inside $P_g$, and
$P_H-P_A=\Gamma=\Omega_H^{-1}-\Omega_A^{-1}$ gives (iv).
\end{proof}

\subsection{Attribute-specific assessments}
\label{app:basis-proof}

The following corollary is the statement behind
Equation~(\ref{eq:workload-precision-gap}). Write $\lambda_i=\Lambda_{ii}$,
$\omega_{g,i}=(\Omega_g)_{ii}$, and
$\pi_{g,i}:=\lambda_i^{-1}+\omega_{g,i}^{-1}$, the precision on
attribute $i$ available before any assessment.

\begin{corollary}[Attribute-specific assessments]
\label{cor:basis-menu}
Let $L=d$, let task $i$ measure attribute $i$, so that $a_i$ is the
$i$th coordinate unit vector, suppose $\theta_i\ne0$ for every $i$, and
let $\Lambda$, $\Sigma$, $T$, and $\SA$ be diagonal. Put
$S:=\sum_{k=1}^d|\theta_k|\sqrt{c_k}>0$. Then:
\begin{enumerate}[label=(\alph*),leftmargin=*,nosep]
\item the infimum in Equation~(\ref{eq:design-problem}) is attained at
the unique point $\tilde t_i=|\theta_i|S/\sqrt{c_i}$, with $W_0=S^2$
and $w^*_i=\operatorname{sgn}(\theta_i)\sqrt{c_i}/S$;
\item $\xi_{g,i}=\pi_{g,i}$ and
$\varepsilon_*=\min_{g\in\{H,A\},\,i}|\theta_i|S/(\sqrt{c_i}\,\pi_{g,i})$;
\item for $0<\varepsilon<\varepsilon_*$ the optimal allocation under
protocol $g$ is unique, equals
$t^*_{g,i}=|\theta_i|S/(\varepsilon\sqrt{c_i})-\pi_{g,i}>0$, and
\[
W_g(\varepsilon)=\frac{S^2}{\varepsilon}-\sum_{i=1}^d c_i\pi_{g,i},
\qquad
W_A(\varepsilon)-W_H(\varepsilon)
=\sum_{i=1}^d c_i\Big(\frac{1}{\omega_{H,i}}-\frac{1}{\omega_{A,i}}\Big).
\]
\end{enumerate}
\end{corollary}

\begin{proof}
(a) With $a_i$ the unit vectors, $J(t)=\diag(t)$, so $J(t)\succ0$ if
and only if every $t_i>0$, and then
$\theta^\top J(t)^{-1}\theta=\sum_i\theta_i^2/t_i$. For every feasible
$t$, the Cauchy--Schwarz inequality gives
\[
S^2=\Big(\sum_{i=1}^d\sqrt{c_it_i}\,\frac{|\theta_i|}{\sqrt{t_i}}\Big)^2
\le\Big(\sum_{i=1}^d c_it_i\Big)\Big(\sum_{i=1}^d\frac{\theta_i^2}{t_i}\Big)
\le\sum_{i=1}^d c_it_i ,
\]
with equality throughout if and only if $t_i\propto|\theta_i|/\sqrt{c_i}$
and $\sum_i\theta_i^2/t_i=1$, that is, $t_i=|\theta_i|S/\sqrt{c_i}$.
This point is feasible and attains the bound, so it is the unique
minimizer, $W_0=S^2$, and
$w^*_i=\theta_i/\tilde t_i=\operatorname{sgn}(\theta_i)\sqrt{c_i}/S$.

(b) With $\Lambda$, $\Sigma$, $T$, and $\SA$ diagonal, $\Omega_g$ and
$P_g$ are diagonal with $(P_g)_{ii}=\pi_{g,i}$, and
$\mathcal S=\{1,\ldots,d\}$. Equation~(\ref{eq:beta-def}) reads
$\xi_{g,i}w^*_i=\pi_{g,i}w^*_i$ coordinatewise, and $w^*_i\ne0$,
so $\xi_{g,i}=\pi_{g,i}$; Equation~(\ref{eq:eps-star}) then gives
the stated $\varepsilon_*$.

(c) Here $P_g+J(t)=\diag(\pi_g+t)$, so the workload problem is
\[
\min_{t\ge0}\ \sum_{i=1}^d c_it_i
\quad\text{subject to}\quad
\sum_{i=1}^d\frac{\theta_i^2}{\pi_{g,i}+t_i}\le\varepsilon .
\]
Let $s_i=\pi_{g,i}+t_i$. For every feasible $t$, Cauchy--Schwarz as in
(a) gives $S^2\le(\sum_i c_is_i)(\sum_i\theta_i^2/s_i)\le\varepsilon\sum_ic_is_i$,
hence
\[
\sum_{i=1}^d c_it_i\ \ge\ \frac{S^2}{\varepsilon}-\sum_{i=1}^d c_i\pi_{g,i},
\]
with equality if and only if $s_i=|\theta_i|S/(\varepsilon\sqrt{c_i})$
for every $i$ and the constraint binds. The corresponding
$t^*_{g,i}=|\theta_i|S/(\varepsilon\sqrt{c_i})-\pi_{g,i}$ is
nonnegative for every $i$ exactly when
$\varepsilon\le|\theta_i|S/(\sqrt{c_i}\pi_{g,i})$ for every $i$, and
strictly positive for $\varepsilon<\varepsilon_*$. It is then feasible
and attains the lower bound, so it is the unique optimal allocation and
$W_g(\varepsilon)=S^2/\varepsilon-\sum_ic_i\pi_{g,i}$. Subtracting the
two protocols cancels $S^2/\varepsilon$ and the prior precisions
$\lambda_i^{-1}$, leaving
$\sum_ic_i(\pi_{H,i}-\pi_{A,i})=\sum_ic_i(\omega_{H,i}^{-1}-\omega_{A,i}^{-1})$.
This agrees with Theorem~\ref{thm:verification-paradox-full}: here
$t^*_g=\tilde t/\varepsilon-\xi_g$ and
$W_0\,w^{*\top}P_gw^*=\sum_ic_i\pi_{g,i}$.
\end{proof}

\begin{remark}
Diagonality of $\Lambda$ is used only for the explicit $\varepsilon_*$
and $t^*_g$. Since $w^*$ depends only on the menu, the costs, and the
rubric, Theorem~\ref{thm:verification-paradox-full}(iv) gives
$W_A(\varepsilon)-W_H(\varepsilon)=W_0\,w^{*\top}\Gamma w^*
=\sum_ic_i(\omega_{H,i}^{-1}-\omega_{A,i}^{-1})$ for every
$\Lambda\succ0$ whenever $\Sigma$, $T$, and $\SA$ are diagonal and
$0<\varepsilon<\varepsilon_*$, with $\varepsilon_*$ as in
Equation~(\ref{eq:eps-star}).
\end{remark}

\section{Proofs for Section~\ref{sec:effort-repair}}
\label{app:effort-repair}

\subsection{Preliminaries}

\paragraph{Panel covariance under input level $E$.}
With input level $E$, the assisted reports are
$Y^A_j=x+(I-E)b+(I-E)\zeta_j+E\epsilon_j$, so the panel mean has error
$(I-E)b+(I-E)\bar\zeta+E\bar\epsilon$ with the three terms independent,
and
\[
\begin{aligned}
 \Omega_A(E)
&=(I-E)T_D(I-E)^\top+\frac{(I-E)\Sigma_D(I-E)^\top+E\Sigma E^\top}{K} \\
&=(I-E)\,\Omega_D\,(I-E)^\top+E\,\Omega_H\,E^\top ,   
\end{aligned}
\]
using $\Omega_D=T_D+\Sigma_D/K$ and $\Omega_H=\Sigma/K$. For $E=eI$
this is $(1-e)^2\Omega_D+e^2\Omega_H$, whose derivative in $e$ is
$-2(1-e)\Omega_D+2e\Omega_H$, equal to $-2\Omega_D$ at $e=0$. This is
Equation~(\ref{eq:uniform-effort-covariance}). Since
$(1-e)^2+e^2>0$, $\Omega_A(eI)\succ0$ for every $e\in[0,1]$.

\paragraph{The ratio $r$.}
Substituting $u=\Omega_H^{-1/2}v$,
\[
\max_{u\ne0}\frac{u^\top\Omega_D u}{u^\top\Omega_H u}
=\max_{v\ne0}\frac{v^\top\Omega_H^{-1/2}\Omega_D\Omega_H^{-1/2}v}{v^\top v}
=\lambda_{\max}(M),
\qquad
M:=\Omega_H^{-1/2}\Omega_D\Omega_H^{-1/2}\succ0 .
\]
Write $C:=\Sigma^{-1/2}(T_D+\Sigma_D)\Sigma^{-1/2}$ and
$B:=\Sigma^{-1/2}T_D\Sigma^{-1/2}$, so that $\kappa=\lambda_{\max}(C)$
and $\rho=\lambda_{\max}(B)$. Since $\Omega_H^{-1/2}=\sqrt K\,\Sigma^{-1/2}$
and $\Omega_D=(KT_D+\Sigma_D)/K$,
\begin{equation}
M=\Sigma^{-1/2}(KT_D+\Sigma_D)\Sigma^{-1/2}=C+(K-1)B .
\label{eq:M-decomposition}
\end{equation}

\subsection{Proof of Theorem~\ref{thm:effort-threshold}}

\emph{Equivalence.} Fix $e\in[0,1]$. Applied, for each rubric
$\theta\ne0$, to the assisted panel with covariance $\Omega_A(eI)$,
Proposition~\ref{prop:dominance} says that
$W_A(\varepsilon;eI)\le W_H(\varepsilon)$ for every assessment menu,
positive cost vector, and target if and only if
$\Omega_A(eI)\preceq\Omega_H$. This condition does not involve $\theta$,
so statement (b) is equivalent to $\Omega_A(eI)\preceq\Omega_H$. It
remains to show that $\Omega_A(eI)\preceq\Omega_H$ if and only if
$e\ge e_H$. Conjugating by $\Omega_H^{-1/2}$ and using
Equation~(\ref{eq:uniform-effort-covariance}),
\[
\Omega_A(eI)\preceq\Omega_H
\iff (1-e)^2M+e^2I\preceq I
\iff (1-e)^2M\preceq(1-e^2)\,I .
\]
At $e=1$ both sides vanish, so the condition holds, and $1\ge e_H$
because $e_H<1$. For $e\in[0,1)$, dividing by $1-e>0$ gives
$(1-e)M\preceq(1+e)I$, that is, $(1-e)\,r\le1+e$, that is,
$e\ge(r-1)/(r+1)$; together with $e\ge0$ this is $e\ge e_H$. This
proves (a)$\Leftrightarrow$(b). In particular, for $e<e_H$ the panel
covariance is not dominated, and Proposition~\ref{prop:dominance}
provides, for any rubric, an assessment menu, positive costs, and a
target with $W_A(\varepsilon;eI)>W_H(\varepsilon)$, as stated after the
theorem.

\emph{Bounds.} By Equation~(\ref{eq:M-decomposition}) and
$\Sigma_D\succeq0$, $M-KB=\Sigma^{-1/2}\Sigma_D\Sigma^{-1/2}\succeq0$,
so $r\ge\lambda_{\max}(KB)=K\rho$. By subadditivity of the largest
eigenvalue, $r=\lambda_{\max}(C+(K-1)B)\le\kappa+(K-1)\rho$. The
function $f(x):=(x-1)_+/(x+1)$ is nondecreasing on $[0,\infty)$ and
$e_H=f(r)$, hence
$f(K\rho)\le e_H\le f(\kappa+(K-1)\rho)$, which is
Equation~(\ref{eq:effort-rho-bound}).
\qed

\subsection{Consequences of Equation~(\ref{eq:effort-rho-bound})}

\emph{Consequences.} If $(K-1)\rho\le1-\kappa$, the numerator of the
upper bound is $(\kappa+(K-1)\rho-1)_+=0$, so $e_H=0$. If $\rho>1/K$,
the lower bound is $(K\rho-1)/(K\rho+1)>0$, so $e_H>0$ whatever
$\Sigma_D$ is. Because $B\preceq C$ when $\Sigma_D\succeq0$, always
$\rho\le\kappa$; if $T_D+\Sigma_D\prec\Sigma$, then $C\prec I$ and
$\kappa<1$, so $f$ nondecreasing gives
\[
e_H\le f\big(\kappa+(K-1)\rho\big)\le f\big(1+(K-1)\rho\big)
=\frac{(K-1)\rho}{2+(K-1)\rho},
\]
which for $K=3$ equals $\rho/(1+\rho)$; this is at most $\rho$ since
$1+\rho\ge1$, and below $1/2$ because $\rho<1$.

\subsection{Proof of Proposition~\ref{cor:ac-specific-threshold}}
\label{app:effort-proof}

\emph{Equation~(\ref{eq:effort-exact-gap}).} The quantities $W_0$ and
$w^*$ in Theorem~\ref{thm:verification-paradox} are determined by the
assessment menu, the costs, and the rubric alone, while the panel
enters only through $\Omega_A$. Applying the theorem to the assisted
panel with covariance $\Omega_A(E)$, with $\varepsilon_*(E)$ its
threshold, and subtracting the human-only expression gives
Equation~(\ref{eq:effort-exact-gap}) for $0<\varepsilon<\varepsilon_*(E)$.
Since $W_0>0$, the right-hand side is nonpositive if and only if
$w^{*\top}\Omega_A(E)^{-1}w^*\ge w^{*\top}\Omega_H^{-1}w^*$.

\emph{$e_W$ is well defined.} Let
$g(e):=w^{*\top}\Omega_A(eI)^{-1}w^*$ for $e\in[0,1]$; it is continuous
because $\Omega_A(eI)\succ0$ depends continuously on $e$, and
$g(1)=w^{*\top}\Omega_H^{-1}w^*$ because $\Omega_A(I)=\Omega_H$. The set
in Equation~(\ref{eq:workload-effort-threshold}) is
$\mathcal I:=\{e\in[0,1]:\min_{e'\in[e,1]}g(e')\ge g(1)\}$. It contains $1$,
and $e\mapsto\min_{[e,1]}g$ is continuous and nondecreasing, so $\mathcal I$ is
a nonempty closed interval containing $1$; its minimum $e_W$ exists,
and every $e\ge e_W$ belongs to $\mathcal I$.

\emph{First claim.} For $e\ge e_W$ we have $e\in \mathcal I$, hence
$g(e)\ge g(1)$, and Equation~(\ref{eq:effort-exact-gap}) with $E=eI$
gives $W_A(\varepsilon;eI)-W_H(\varepsilon)=W_0\,(g(1)-g(e))\le0$ for
every $0<\varepsilon<\varepsilon_*(eI)$.

\emph{Second claim.} By the proof of
Theorem~\ref{thm:effort-threshold}, $\Omega_A(e'I)\preceq\Omega_H$ for
every $e'\ge e_H$; inverting, $\Omega_A(e'I)^{-1}\succeq\Omega_H^{-1}$
and $g(e')\ge g(1)$ for every $e'\in[e_H,1]$. Thus $e_H\in \mathcal I$ and
$e_W\le e_H$.
\qed

\subsection{Attribute-specific Input}

Suppose the primitive covariances are diagonal and
$E=\diag(e_1,\ldots,e_d)$. Then $T(E)$, $\SA(E)$, and, by the first
display of this appendix, $\Omega_A(E)$ are diagonal, with
$(\Omega_A(E))_{ii}=(1-e_i)^2\omega_{D,i}+e_i^2\omega_{H,i}$, where
$\omega_{D,i}=\tau_i+\gamma_i/K$ and $\omega_{H,i}=\sigma_i/K$. For
attribute-specific assessments and diagonal $\Lambda$, the reduction of
Section~\ref{sec:verification-paradox} therefore applies with
$\omega_{A,i}=\omega_{A,i}(E)$, and
Equation~(\ref{eq:workload-precision-gap}) becomes
Equation~(\ref{eq:effort-exact-gap-diagonal}) for
$0<\varepsilon<\varepsilon_*(E)$.

The right-hand side of Equation~(\ref{eq:effort-exact-gap-diagonal}) is
linear in $c$. If every term in parentheses is nonpositive, it is
nonpositive for every positive cost vector; if the $i$th term is
positive, taking $c_i$ large enough makes it positive. Hence the excess
workload is removed for every cost vector if and only if
$(1-e_i)^2\omega_{D,i}+e_i^2\omega_{H,i}\le\omega_{H,i}$ for every $i$.
Dividing by $\omega_{H,i}$, this is the scalar case of the computation
in the proof of Theorem~\ref{thm:effort-threshold}, with $M$ replaced
by $r_i=\omega_{D,i}/\omega_{H,i}=(K\tau_i+\gamma_i)/\sigma_i$; it
holds if and only if $e_i\ge e_{H,i}=(r_i-1)_+/(r_i+1)$. The
conditions are coordinatewise, so the set of such $E$ is the product of
the intervals $[e_{H,i},1]$, whose smallest element is $E_H$; and
$e_{H,i}>0$ if and only if $r_i>1$. Finally, with diagonal primitives
$M=\diag(r_1,\ldots,r_d)$, so $r=\max_i r_i$ and, as $f$ is
nondecreasing, $e_H=f(r)=\max_i f(r_i)=\max_i e_{H,i}$.

\subsection{The instance of Section~\ref{sec:verification-paradox}}

With $K=3$, $\Sigma=3I$, $T_D=\diag(1/3,1)$, and
$\Sigma_D=\diag(1/2,2/3)$: $C=\diag(5/18,5/9)$ and $B=\diag(1/9,1/3)$,
so $\kappa=5/9$, $\rho=1/3$, and $M=C+2B=\diag(1/2,11/9)$ gives
$r=11/9=\kappa+2\rho$; hence $e_H=(2/9)/(20/9)=1/10$ attains the upper
bound in Equation~(\ref{eq:effort-rho-bound}). The attribute
thresholds are $e_{H,1}=0$ and $e_{H,2}=1/10$, so
$E_H=\diag(0,1/10)$ and $\Omega_A(E_H)=\diag(1/2,1)\preceq\Omega_H=I$.

For the assessment problem of Figure~\ref{fig:one}, $c=(1,25)$ and
Equation~(\ref{eq:effort-exact-gap-diagonal}) reads
\[
G(e_1,e_2)=\Big(1-\frac{1}{\omega_1(e_1)}\Big)
+25\Big(1-\frac{1}{\omega_2(e_2)}\Big),
\quad
\omega_1(e)=\tfrac12(1-e)^2+e^2,\quad
\omega_2(e)=\tfrac{11}{9}(1-e)^2+e^2 .
\]
Input on the second attribute alone: $G(0,e_2)=0$ if and only if
$\omega_2(e_2)=25/24$, that is, $160e_2^2-176e_2+13=0$, whose root in
$[0,1]$ is $e_2=(22-\sqrt{354})/40\approx0.080$; since
$\omega_2\le25/24$ on $[e_2,1]$, the excess workload stays removed
beyond it. On the uniform path, $G(e,e)=0$ at $e\approx0.073$, and
$G(e,e)\le0$ for all larger $e$: both terms are nonincreasing on
$[0,1/3]$, and for $e\ge1/10$ both are nonpositive because
$\omega_1\le1$ on $[0,1]$ and $\omega_2\le1$ on $[1/10,1]$. Hence
$e_W\approx0.07$, against $e_H=1/10$.

\subsection{Costly Reviewer Input}
\label{app:reviewer-cost}
 
The model takes AC capacity as the binding constraint, so reviewer input does not enter the objective. Here we add it and show that the conclusion of Section~\ref{sec:effort-repair} carries over: with a small amount of independent reviewer judgment, assisted reviewing has a lower total workload than human-only reviewing, and than unmodified AI drafts unless reviewer effort is expensive.
 
\paragraph{Total workload.}
Reviewer effort and AC verification are measured in different units. Let $h_R>0$ be the cost of one fully independent review in units of AC work. We assume that reviewer cost is proportional to reviewer input: under uniform input $E=eI$, each reviewer incurs $h_Re$, so the $K$ reviewers together incur $h_RKe$. We define the total workload as
\[
W_{\mathrm{tot}}(\varepsilon;e):=W_A(\varepsilon;eI)+h_RKe,\qquad e\in[0,1].
\]
The endpoints are unmodified AI drafts, $W_{\mathrm{tot}}(\varepsilon;0)=W_A(\varepsilon;0)$, and human-only reviewing, $W_{\mathrm{tot}}(\varepsilon;1)=W_H(\varepsilon)+h_RK$, since $E=I$ recovers human-only reports.
 
\begin{theorem}
\label{thm:reviewer-cost}
Let $e_H$ be the threshold of Theorem~\ref{thm:effort-threshold}. For every rubric, assessment menu, positive cost vector, and target $\varepsilon>0$ with $W_H(\varepsilon)<\infty$, and every $h_R>0$,
\[
W_{\mathrm{tot}}(\varepsilon;e_H)\ \le\ W_{\mathrm{tot}}(\varepsilon;1)-h_RK(1-e_H)\ <\ W_{\mathrm{tot}}(\varepsilon;1).
\]
\end{theorem}
 
\begin{proof}
By Theorem~\ref{thm:effort-threshold}, $W_A(\varepsilon;e_HI)\le W_H(\varepsilon)<\infty$. Hence
\[
W_{\mathrm{tot}}(\varepsilon;e_H)\le W_H(\varepsilon)+h_RKe_H
=W_{\mathrm{tot}}(\varepsilon;1)-h_RK(1-e_H),
\]
and the strict inequality follows from $e_H=(r-1)_+/(r+1)<1$.
\end{proof}

Under this cost model, assisted reviewing with input $e_H$ therefore has a lower total workload than human-only reviewing whatever the exchange rate $h_R$: the AC works no more, and each reviewer incurs only a fraction $e_H$ of the cost of an independent review. In the instance of Section~\ref{sec:verification-paradox}, $e_H=1/10$: an input weight of one tenth removes the $48\%$ excess AC workload at one tenth of the cost of an independent review per reviewer.

Theorem~\ref{thm:reviewer-cost} compares the repaired protocol with human-only reviewing. The next result compares it with unmodified AI drafts.
 
\begin{proposition}
\label{prop:first-order-saving}
Under the hypotheses of Theorem~\ref{thm:verification-paradox}, suppose $\varepsilon<\varepsilon_*(eI)$ for all $e\in[0,\delta)$, for some $\delta>0$. Then the right derivative of the total workload at $e=0$ is
\[
\frac{\partial W_{\mathrm{tot}}}{\partial e}(\varepsilon;0)=h_RK-2W_0\,w^{*\top}\Omega_D^{-1}w^* .
\]
In particular, if $h_RK<2W_0\,w^{*\top}\Omega_D^{-1}w^*$, some positive input level gives a strictly lower total workload than unmodified AI drafts.
\end{proposition}
 
\begin{proof}
For $e\in[0,\delta)$, Equation~(\ref{eq:effort-exact-gap}) gives
$W_A(\varepsilon;eI)=W_H(\varepsilon)+W_0\,w^{*\top}\big(\Omega_H^{-1}-\Omega_A(eI)^{-1}\big)w^*$.
By Equation~(\ref{eq:uniform-effort-covariance}), $\Omega_A(0)=\Omega_D$ and the derivative of $\Omega_A(eI)$ at $e=0$ is $-2\Omega_D$, so the derivative of $\Omega_A(eI)^{-1}$ at $e=0$ is $-\Omega_D^{-1}(-2\Omega_D)\Omega_D^{-1}=2\Omega_D^{-1}$. Hence $\frac{\partial}{\partial e}W_A(\varepsilon;eI)=-2W_0\,w^{*\top}\Omega_D^{-1}w^*$ at $e=0$, and adding the reviewers' cost $h_RKe$ gives the claim. If the derivative is negative, $W_{\mathrm{tot}}(\varepsilon;e)<W_{\mathrm{tot}}(\varepsilon;0)$ for small $e>0$.
\end{proof}

The AC's saving is first order in the input, because independent judgment reduces the draft error at first order while human error enters only at second order (Equation~\ref{eq:uniform-effort-covariance}). A small amount of input therefore lowers the total workload relative to unmodified AI drafts unless reviewer effort is expensive relative to AC verification, with the explicit bound $h_RK<2W_0\,w^{*\top}\Omega_D^{-1}w^*$.

\subsection{Unobserved Reviewer Input}
\label{app:unknown-input}

Section~\ref{sec:effort-repair} takes the AC to know the input level $E$ and the model parameters. In practice, the AC cannot observe $E$ and may not know the error structure of the AI drafts. Here we show that the AC needs neither: knowing that reviewer input is at least the threshold is enough to avoid the workload increase, with no cost of identifying the human contribution in each report.

Suppose the reports are assisted with some input $E$ that the AC does not observe, and the AC proceeds exactly as under human-only reviewing. For a fixed allocation $t\in\mathbb{R}^L_+$, the AC combines the panel mean $\bar Y^A$ with the AC's own assessments as if the reports were human-only,
\[
\tilde m(t):=\tilde V(t)\Big(\Lambda^{-1}m_0+\Omega_H^{-1}\bar Y^A+\sum_{\ell:t_\ell>0} t_\ell a_\ell Z_\ell\Big),
\qquad
\tilde V(t):=\big(\Lambda^{-1}+\Omega_H^{-1}+J(t)\big)^{-1},
\]
and evaluates the allocation by the human-only risk $\risk_H(t)=\theta^\top\tilde V(t)\theta$. This uses only what the AC would need without AI assistance.

\begin{theorem}
\label{thm:unknown-input}
Suppose $\Omega_A(E)\preceq\Omega_H$. Then for every fixed allocation $t\in\mathbb{R}^L_+$,
\[
\mathbb E\big[(\theta^\top\tilde m(t)-q)^2\big]\le \risk_H(t).
\]
Consequently, every allocation that reaches the target $\varepsilon$ under human-only reviewing also reaches it here, and the AC needs a workload of at most $W_H(\varepsilon)$ without knowing $E$.
\end{theorem}

\begin{proof}
Write $\bar Y^A=x+\xi$ with $\xi\sim\Normal(0,\Omega_A(E))$, and $Z_\ell=a_\ell^\top x+\eta_\ell$ with $\eta_\ell\sim\Normal(0,1/t_\ell)$ for $t_\ell>0$. Since $\tilde V(t)\big(\Lambda^{-1}+\Omega_H^{-1}+J(t)\big)=I$,
\[
\tilde m(t)-x=\tilde V(t)\Big(\Lambda^{-1}(m_0-x)+\Omega_H^{-1}\xi+\sum_{\ell:t_\ell>0}t_\ell a_\ell\eta_\ell\Big).
\]
For fixed $t$, the variables $m_0-x$, $\xi$, and $(\eta_\ell)$ are independent with mean zero, so the three terms in parentheses have covariances $\Lambda^{-1}$, $\Omega_H^{-1}\Omega_A(E)\Omega_H^{-1}$, and $J(t)$. The error covariance is therefore
\[
\tilde V(t)\big(\Lambda^{-1}+\Omega_H^{-1}\Omega_A(E)\Omega_H^{-1}+J(t)\big)\tilde V(t)
=\tilde V(t)+\tilde V(t)\,\Omega_H^{-1}\big(\Omega_A(E)-\Omega_H\big)\Omega_H^{-1}\,\tilde V(t)
\preceq\tilde V(t),
\]
because $\Omega_A(E)\preceq\Omega_H$. Taking the quadratic form in $\theta$ gives the bound. The last claim follows by taking the human-only optimal allocation, whose cost is $W_H(\varepsilon)$.
\end{proof}

By Theorem~\ref{thm:effort-threshold}, the condition holds for every uniform input $e\in[e_H,1]$. A venue policy that secures this minimum input therefore lets the AC ignore how each report was produced, and the AC's workload is no higher than the human-only workload $W_H(\varepsilon)$.

Knowing the actual report covariance $\Omega_A(E)$ can lower the workload further, to $W_A(\varepsilon;E)\le W_H(\varepsilon)$, so reading disclosures is optional and pays when its cost is below that additional saving.

\subsection{Optimal Reviewer Input}
\label{app:optimal-input}

Section~\ref{sec:effort-repair} characterizes the least reviewer input that avoids the increase in AC workload. Here we characterize the input that minimizes this workload, in the attribute-specific setting of Section~\ref{sec:effort-repair}. Recall that on attribute $i$ the panel means of human-only reports and of AI drafts have error variances $\omega_{H,i}=\sigma_i/K$ and $\omega_{D,i}=\tau_i+\gamma_i/K$, where $\sigma_i$, $\tau_i$, and $\gamma_i$ are the variances of the human error, the shared AI error, and the draft-specific AI error. Under input $E=\diag(e_1,\ldots,e_d)$, the panel mean of assisted reports has error variance $\omega_{A,i}(e_i)=(1-e_i)^2\omega_{D,i}+e_i^2\omega_{H,i}$, a convex quadratic in $e_i$ that is minimized at
\[
e_i^\star:=\frac{\omega_{D,i}}{\omega_{D,i}+\omega_{H,i}}=\frac{K\tau_i+\gamma_i}{K\tau_i+\gamma_i+\sigma_i}.
\]
Let $E^\star:=\diag(e_1^\star,\ldots,e_d^\star)$.

\begin{proposition}
\label{prop:optimal-input}
For every diagonal input $E$ and every rubric, assessment menu, positive cost vector, and target $\varepsilon>0$, $W_A(\varepsilon;E^\star)\le W_A(\varepsilon;E)$.
\end{proposition}

\begin{proof}
Since $e_i^\star$ minimizes $\omega_{A,i}$ for every $i$, $\Omega_A(E^\star)\preceq\Omega_A(E)$ for every diagonal $E$. The first part of the proof of Proposition~\ref{prop:dominance} uses the two panels only through the order of their covariances; applied to the panels with covariances $\Omega_A(E^\star)$ and $\Omega_A(E)$, it gives the claim.
\end{proof}

The AC's workload is therefore lowest when each report weights the reviewer's own judgment by the AI-draft panel's share of the combined error variance. This weight increases with the shared error $\tau_i$, which does not average out across reviewers. It is larger than the threshold of Section~\ref{sec:effort-repair}: with $r_i=\omega_{D,i}/\omega_{H,i}$, $e_i^\star=r_i/(r_i+1)>(r_i-1)_+/(r_i+1)=e_{H,i}$.

\section{Experiment Details}\label{app:exp_detail}

 \subsection{Dataset}
 Of the 82 released papers, 54 have at least three human reviews with complete item text and three released AI reviews (one each from GPT-5.2, Claude Opus 4.5 and Gemini~3.0~Pro). When a paper has more than three human reviews, first three reviews in the dataset are chosen.
 
\subsection{Reports and items ranking}
\label{app:exp-reports}
 
All model calls use \texttt{gpt-6-sol} with medium reasoning effort. 
 
\paragraph{Capped human report $H$.} The released AI reviewers were instructed to write at most five significant items. Human reviews are longer and more variable (mean 8.69 items, median 7). To compare reports of similar length, we cap human reviews at five items. For review with more than five items, the model selects exactly five items with the prompt below. 
 
\begin{verbatim}
You are prioritizing an existing scientific peer-review report
that contains more than five review items. Select EXACTLY 
FIVE of its items, ordered from highest to lowest priority,
so that the five retained items preserve as much
of the reviewer's substantive information as possible.
 
Prioritize concerns that, if valid, materially affect the 
paper's central claims, technical validity, conclusions,
originality, or interpretation. Use the support and 
specificity present in the supplied text to distinguish
substantive concerns from generic or unsupported 
assertions. Minor style, formatting, and purely 
administrative comments have lower priority.
Prefer items that express different concerns; select two 
items with the same specific concern and stance only if no 
other item remains.
 
You have the review text, not an independent investigation 
of the paper. Do not invent evidence, repair a claim, 
rewrite an item, or infer expert annotations. Select only
the supplied item IDs. Do not combine items. Return JSON 
with selected_ids and a short selection_reason.
\end{verbatim}

\paragraph{Human-informed revision $M_\alpha$.} We randomly draw $\lfloor \alpha n + u\rfloor$ items from human reviews $H$, where $n$ is the number of items in $H$ and $u\sim\mathrm{Uniform}(0,1)$. The expected packet size is exactly $\alpha n$. 
The editor receives the AI draft and the packet, each item shown with its source role, and returns at most five original identifiers. The prompt is shown as below.

\begin{verbatim}
An AI draft is the starting point for a scientific peer-
review report. A human reviewer has supplied the additional
original items below. Revise the selection of items for the
final report using both sources.
 
Select AT MOST FIVE of its most scientifically significant 
substantive review items, ordered from highest to lowest 
priority.
 
Prioritize concerns that, if valid, materially affect the 
paper's central claims, technical validity, conclusions,
originality, or interpretation. Use the support and 
specificity present in the supplied text to distinguish
substantive concerns from generic or unsupported 
assertions. Minor style, formatting, and purely 
administrative comments have lower priority.
Do not select two items that express the same specific
concern and stance. Aim to retain four or five items: when 
a lower-priority item still raises a
distinct substantive concern, include it rather than 
stopping early. Retain fewer than four only if the report  
contains fewer than four distinct substantive concerns.
 
Keep strong draft items; replace or omit them when the 
supplied human material provides a more significant, better-
supported concern. Do not prefer either source merely 
because it is human or AI. There is no quota for items from 
either source. Identical or paraphrased repetitions are not
independent corroboration.
 
Select only original IDs from this draft and this human 
packet. Do not invent, rewrite, combine, or split items. 
Return selected_ids in priority order and a short 
selection reason.
\end{verbatim}
 
\paragraph{Item group}
\label{app:exp-index}
 
To count distinct items, all items of a paper are partitioned once into items groups by the model, using a strict same-concern rule. 
 
\begin{verbatim}
You are indexing the review items written about one 
scientific paper. Partition ALL supplied items into groups. 
Two items may share a group only when they express the same 
specific scientific concern with a compatible stance. 
Referring to the same experiment, section, broad topic, or 
weakness category is not sufficient. A validity critique 
and a novelty critique are different concerns. Do not merge 
opposing positions. Avoid chains in which A resembles B and 
B resembles C but A and C express different concerns.
 
Every supplied item ID must appear in exactly one group; an 
item without a match forms a group of its own. Do not 
rewrite, summarize, or judge the items. Return JSON 
with groups, a list of lists of item IDs.
\end{verbatim}
 
Panel coverage $N_{\mathrm{FP}}$ counts the groups of a panel that contain at least one FP item. 
 
\paragraph{Simulated AC}
For a panel condition the simulated AC receives every concern group visible to that panel and prompted by  
 
\begin{verbatim}
You are preparing a prioritized extractive feedback list for 
an area chair. The supplied groups collect variants of the same
specific concern. For each group, choose the one eligible 
ORIGINAL item that best states a scientifically important, 
credible, specific, and adequately supported concern. Then rank 
all groups from highest to lowest priority for feedback.
 
Judge only the material supplied. Do not prefer an item 
because of human or AI origin. Repeated text inherited from 
a draft is not independent corroboration. Pay attention to 
substantive corrections or qualifications when present.
 
The first five items will form the short feedback list. 
Include lower-priority groups later so that the entire 
ordered list is available. Choose exactly one eligible 
original variant per group. Do not rewrite or combine 
items. Some records may be marked context_only: they may 
inform your judgment but their IDs may not be selected.
 
Return ranked_items, each with group_id and item_id, in 
priority order.
\end{verbatim}

\paragraph{Choice of the target.}
The simulated AC is required to confirm three FP concerns. A report holds about two FP concerns on average and a panel five to six, so three is the smallest target that a single report does not meet on average, which requires the AC to combine reports, while most panels can still supply it. A target of five would use up nearly all the FP concerns an average panel holds, and some panels could not supply it. A target of two would not require a panel at all. $FP_5$ complements $R_3$. It fixes the inspection cost instead of the target and so involves no target.

\paragraph{Inference.}
We report means over papers and pointwise 95\% percentile intervals from 10,000 paired paper-bootstrap resamples.

\subsection{Correspondence between the Model and the Experiment}
\label{app:correspondence}

Table~\ref{tab:correspondence} maps each experimental quantity to its corresponding theoretical quantity for which it serves as a proxy.

\begin{table}[h]
\caption{Model quantities and their experimental counterparts.}
\label{tab:correspondence}
\begin{center}
\small
\renewcommand{\arraystretch}{1.2}
\begin{tabular}{@{}p{0.48\linewidth}p{0.48\linewidth}@{}}
\toprule
Model & Experiment Proxy \\
\midrule
Attributes $x$ of the paper & Item groups; each group concerns one or more attributes \\
Individual accuracy & FP rate of a report \\
Human-only report $Y_j^H$ & Human report $H$ \\
AI draft, $E=0$ & AI report $A$ \\
Input weight $E$ & Exposure fraction $\alpha$ \\
Information in the panel, $\Omega_g^{-1}$ & $N_{\mathrm{FP}}$, distinct FP concerns in the panel \\
Shared error $T$ & $L_{\mathrm{FP}}$ in excess of the human-panel level \\
Assessment task, cost $c_\ell$ & Inspection of one representative item at unit cost \\
Target $\varepsilon$ & Confirm three distinct FP concerns \\
Minimum workload $W_g(\varepsilon)$ & $R_3=\min\{\mathrm{pos}_3,15\}$ \\
Risk $\risk_g(t)$ at fixed effort & $FP_5$ \\
\bottomrule
\end{tabular}
\end{center}
\end{table}

\end{document}